\documentclass{article}

\PassOptionsToPackage{hyphens}{url}
\usepackage[utf8]{inputenc}
\usepackage[T1]{fontenc}
\usepackage{microtype}
\usepackage{graphicx}
\usepackage{booktabs}
\usepackage{enumitem}
\usepackage{placeins}
\usepackage{tikz}
\usetikzlibrary{arrows.meta,decorations.pathreplacing}
\definecolor{sakiblue}{HTML}{0072B2}
\usepackage{hyperref}

\usepackage[preprint]{icml2027}
\hypersetup{pdfauthor={Songyan Dai},pdfsubject={Preprint}}

\usepackage{amsmath,amssymb,amsthm,mathtools}
\usepackage[capitalize,nameinlink,noabbrev]{cleveref}

\setlist[itemize]{leftmargin=1.2em,itemsep=1pt,topsep=1.5pt}
\setlist[enumerate]{leftmargin=1.4em,itemsep=1pt,topsep=1.5pt}

\newtheorem{theorem}{Theorem}
\newtheorem{proposition}{Proposition}
\newtheorem{corollary}{Corollary}

\theoremstyle{definition}

\crefname{theorem}{Theorem}{Theorems}
\crefname{proposition}{Proposition}{Propositions}
\crefname{corollary}{Corollary}{Corollaries}
\crefname{lemma}{Lemma}{Lemmas}
\crefname{definition}{Definition}{Definitions}
\crefname{remark}{Remark}{Remarks}
\crefname{algorithm}{Algorithm}{Algorithms}

\newcommand{\E}{\mathbb{E}}
\newcommand{\Prob}{\mathbb{P}}
\newcommand{\Var}{\operatorname{Var}}
\newcommand{\TV}{\mathrm{TV}}

\newcommand{\ind}{\mathbf{1}}
\newcommand{\Pv}{P_{\mathrm{v}}}
\newcommand{\Ptrain}{P_{\mathrm{train}}}
\newcommand{\Qs}{Q_S}

\icmltitlerunning{SAKI-RL: Kernel-Independent Sampling-Time Alignment for Aggressive RL Rollouts}

\begin{document}

\twocolumn[
  \icmltitle{SAKI-RL: Kernel-Independent Sampling-Time Alignment for\texorpdfstring{\\}{ }Aggressive Reinforcement Learning Rollouts}

  \begin{icmlauthorlist}
    \icmlauthor{Songyan Dai}{zju}
  \end{icmlauthorlist}
  \icmlaffiliation{zju}{School of Physics, Zhejiang University, Hangzhou, China}
  \icmlcorrespondingauthor{Songyan~Dai}{\mbox{soyonagasaki698@gmail.com}}

  \icmlkeywords{Reinforcement Learning, Large Language Models, Rollout Alignment}
  \vskip 0.3in
]

\begin{NoHyper}\printAffiliationsAndNotice{\raggedright}\end{NoHyper}

\begin{abstract}
Reinforcement learning (RL) for large language models spends most of its time generating rollouts. Standard systems place two coupled jobs inside one rollout engine: performing the computation required for generation and determining the training data distribution. Smaller, quantized, or stale rollouts therefore alter training data, while post-hoc weighting cannot extract signal from all-fail groups. Yet a model's ability to generate complete correct trajectories separates sharply from its value as a local token proposer. We introduce \mbox{\textbf{SAKI-RL}}, which restricts the rollout engine to proposing candidate tokens while a target verifier controls which tokens enter training. When the verifier matches the trainer and depends only on the committed prefix, the rollout distribution is independent of the proposer, turning mismatch into a cost variable. We prove a variance-bias floor and exponential gap for post-hoc weighting, and construct an optimal sparse protocol $\Qs$ avoiding full-vocabulary transfers. In three-seed 7B GRPO on H800, shrinking the proposer from 1.5B ($26.4\%$ pass) to 0.5B ($10.2\%$) lowers token retention by only $2.90$ percentage points, and SAKI-RL moves reward-group composition closer to direct 7B than TIS-2 across all six seed-proposer pairs. Over $16$ fixed update opportunities, the 0.5B proposer cuts training time by $31.2\%$ relative to direct 7B sampling. Across six concurrencies ($N{=}128$, cap $256$), time per committed token drops by $50.4\%$--$57.7\%$ versus BF16 plus scoring.
\end{abstract}

\section{Introduction}
\label{sec:intro}

\begin{figure*}[t]
  \centering
  \begin{tikzpicture}[
  x=1cm, y=1cm,
  font=\footnotesize,
  box/.style={
    draw=black!80, line width=0.45pt, fill=white,
    minimum height=0.58cm, inner xsep=5pt, align=center
  },
  saki/.style={
    draw=sakiblue, line width=0.95pt, fill=white,
    minimum height=0.58cm, inner xsep=5pt, align=center
  },
  arr/.style={-{Latex[length=1.8mm,width=1.1mm]}, draw=black!70, line width=0.5pt},
  sarr/.style={-{Latex[length=1.8mm,width=1.1mm]}, draw=sakiblue, line width=0.7pt},
  guide/.style={draw=black!22, densely dotted, line width=0.45pt}
]
  % Timeline bar at top (4 chronological stages)
  \def\xE{4.50}
  \def\xG{8.05}
  \def\xC{11.45}
  \def\xU{15.10}
  \def\yT{3.45}

  \draw[-{Latex[length=1.9mm,width=1.15mm]}, draw=black!55, line width=0.55pt]
    (2.90, \yT) -- (16.55, \yT);
  \foreach \xx/\lbl in {\xE/Execution, \xG/Generation, \xC/Commit, \xU/Update} {
    \draw[draw=black!65, line width=0.55pt] (\xx, \yT-0.08) -- (\xx, \yT+0.08);
    \node[above=3pt, font=\scriptsize\bfseries, text=black!80] at (\xx, \yT+0.05) {\lbl};
  }
  \node[anchor=west, font=\scriptsize\itshape, text=black!65] at (0.0, \yT+0.02) {Rollout stage};

  % Subtle vertical stage guides
  \draw[guide] (\xE, 0.05) -- (\xE, \yT-0.10);
  \draw[guide] (\xC, 0.05) -- (\xC, \yT-0.10);
  \draw[guide] (\xU, 0.05) -- (\xU, \yT-0.10);

  % Subtle rectangular highlight band for SAKI-RL row only
  \fill[black!4] (-0.05, 0.05) rectangle (16.65, 1.00);

  % Row 1: Numerical alignment (control at Execution)
  \def\yA{2.62}
  \node[anchor=west, align=left, font=\footnotesize\bfseries] at (0.0, \yA)
    {Numerical\\[-1pt]alignment};
  \node[box, minimum width=2.70cm] (a1) at (\xE, \yA) {Matched serving};
  \node[box, minimum width=2.30cm] (a2) at (\xG, \yA) {Generate};
  \node[box, minimum width=2.45cm] (a3) at (\xU, \yA) {Policy update};
  \draw[arr] (a1) -- (a2);
  \draw[arr] (a2) -- node[above=1pt, pos=0.72, font=\scriptsize, text=black!75] {$\sim \Ptrain$} (a3);
  \fill[black!85] (\xE, \yA+0.34) -- ++(-0.11, 0.16) -- ++(0.22, 0) -- cycle;

  % Row 2: Post-hoc correction (intervention at Update; answers drawn from Q)
  \def\yB{1.58}
  \node[anchor=west, align=left, font=\footnotesize\bfseries] at (0.0, \yB)
    {Post-hoc\\[-1pt]correction};
  \node[box, minimum width=2.70cm] (b1) at (\xE, \yB) {Fast serving};
  \node[box, minimum width=2.30cm] (b2) at (\xG, \yB) {Generate};
  \node[box, minimum width=2.45cm] (b3) at (\xU, \yB) {Reweight + update};
  \draw[arr] (b1) -- (b2);
  \draw[arr] (b2) -- node[above=1pt, pos=0.72, font=\scriptsize, text=black!75] {$\sim Q$} (b3);
  \fill[black!85] (\xU, \yB+0.34) -- ++(-0.11, 0.16) -- ++(0.22, 0) -- cycle;

  % Row 3: SAKI-RL (intervention at Commit; answers drawn from P_v)
  \def\yC{0.48}
  \node[anchor=west, align=left, font=\footnotesize\bfseries, text=sakiblue] at (0.0, \yC)
    {SAKI-RL\\[-1pt](ours)};
  \node[box, minimum width=2.70cm] (c1) at (\xE, \yC) {Proposal model};
  \node[box, minimum width=2.30cm] (c2) at (\xG, \yC) {Propose block};
  \node[saki, minimum width=2.35cm, font=\footnotesize\bfseries, text=sakiblue] (c3) at (\xC, \yC)
    {Target verifier};
  \node[box, minimum width=2.45cm] (c4) at (\xU, \yC) {Policy update};
  \draw[arr] (c1) -- (c2);
  \draw[sarr] (c2) -- (c3);
  \draw[sarr] (c3) -- node[above=1pt, font=\scriptsize, text=sakiblue] {$\sim \Pv$} (c4);
  \fill[sakiblue] (\xC, \yC+0.35) -- ++(-0.11, 0.16) -- ++(0.22, 0) -- cycle;

  % Key for triangle marker
  \fill[black!85] (13.35, -0.26) -- ++(-0.09, 0.13) -- ++(0.18, 0) -- cycle;
  \node[anchor=west, font=\scriptsize, text=black!70] at (13.50, -0.20)
    {Point of intervention};
\end{tikzpicture}
  \caption{\textbf{Decoupling rollout computation from the training data distribution.} Triangles mark where each method intervenes along the rollout timeline. Numerical alignment constrains serving execution; post-hoc correction leaves answers drawn from $Q$ and reweights them at update time; \textbf{SAKI-RL} checks candidate blocks at commit time so final answers follow the verifier $\Pv$ while the proposal model stays free to optimize.}
  \label{fig:paradigm}
\end{figure*}
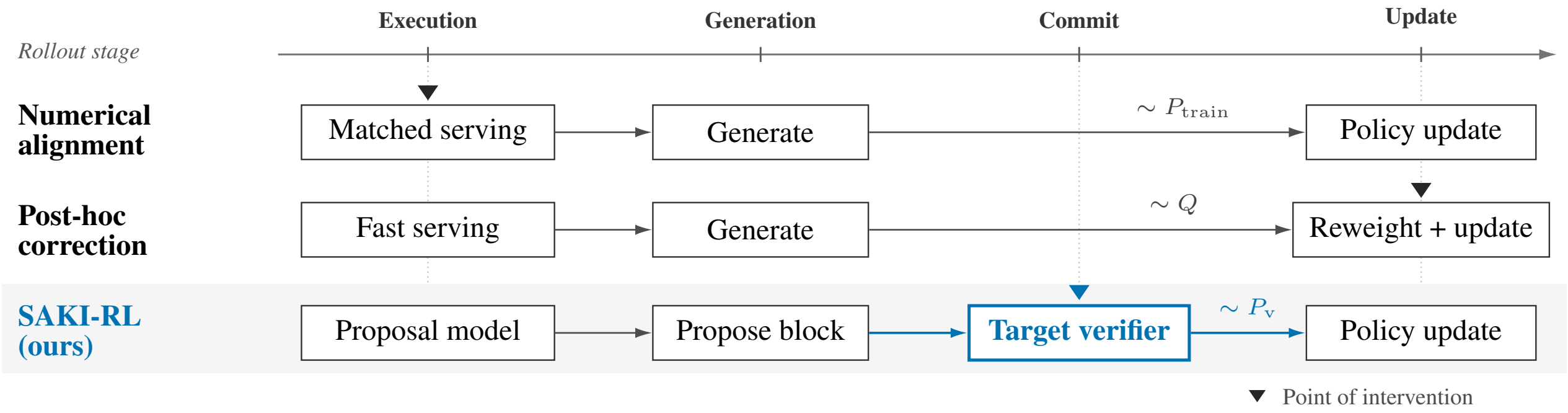

In reinforcement learning with verifiable rewards (RLVR), generating rollout answers dominates training time. Prior work typically treats train-inference mismatch as a probability discrepancy between serving and training engines, addressing it through matched arithmetic or post-hoc reweighting \citep{yao2025tis,zhong2026vexact}. This discrepancy reaches the training data distribution because standard RL architectures assign two coupled responsibilities to the same rollout engine: deciding both \emph{how rollout computation is executed} and \emph{which probability distribution enters training}.

Because those roles are coupled, aggressive serving shortcuts alter learning directly. Under Group Relative Policy Optimization (GRPO) \citep{shao2024deepseekmath}, the learner samples a group of answers per prompt and compares each reward against the group average. If a much smaller or quantized rollout model fails on all six answers, every advantage is zero, and multiplying zero by any importance weight still yields zero gradient. Even when a weaker model produces mixed groups, it often does so on easier prompts while missing harder ones; even matched BF16 engines diverge across scales and architectures (\cref{app:audit}). Existing defenses leave compute and distribution coupled (\cref{fig:paradigm}): numerical alignment restricts serving to matched kernels \citep{zhong2026vexact,zhu2026unimatch}, faster weight sync narrows lag without removing execution drift \citep{lmsys2026p2p}, and post-hoc weighting acts only after answers finish \citep{yao2025tis,li2026grace}.

This raises an architectural question: \textbf{Can a model that is unfit to generate RL training answers directly still serve as a valuable rollout compute component?} A model can be remarkably useful for proposing individual tokens even when it rarely generates a correct answer on its own.

We build \textbf{SAKI-RL} (Sampling-time Alignment, Kernel-Independent for RL) around this separation. SAKI-RL splits three roles: a fast \emph{proposer} suggests candidate tokens; a \emph{verifier} running the target policy (distinct from a downstream reward grader) checks a candidate block in one parallel pass and accepts or resamples tokens to form the final (\emph{committed}) response; and a \emph{reward function} scores the finished answer. Post-hoc weighting depends on complete-trajectory quality, whereas SAKI-RL exploits local proposal quality, turning proposal choices from correctness constraints into cost variables.

We make three contributions:\par\nopagebreak\noindent
\begin{enumerate}[before=\nopagebreak]
  \item \textbf{Statistical separation (\cref{sec:signal}).} We characterize how rollout mismatch shifts which prompts yield mixed rewards, prove a sharp variance-bias floor for zero-preserving post-hoc estimators, and show an exponential gap between finished-answer reweighting and local verification.
  \item \textbf{Decoupled architecture and sparse protocol (\cref{sec:method}).} We establish conditions making the full RL training distribution independent of the proposer, and construct an optimal sparse conditional grid $\Qs$ that verifies candidates without full-vocabulary transfers.
  \item \textbf{Empirical validation (\cref{sec:learning,sec:systems}).} In 7B GRPO on H800, a weak 0.5B proposer recovers target-like reward groups while cutting training time versus direct sampling. Across four proposers on H800, cheaper proposers substantially lower verified rollout cost despite larger distributional mismatch, and an A800 integration reproduces the 0.5B\,$\to$\,7B gains.
\end{enumerate}

\section{Statistical Separation of Generation and Proposal Quality}
\label{sec:signal}

To see why coupling rollout compute to the training distribution is costly, we examine how rollout mismatch affects GRPO with binary verifiable rewards $R(x, y) \in \{0, 1\}$. A prompt $x$ contributes a nonzero policy gradient only when its group of $G \ge 2$ sampled answers contains at least one correct answer and at least one wrong answer. Call this a \emph{mixed-reward group} (event $\mathcal{A}$). Under rollout distribution $Q$ with single-answer pass rate $r_Q(x) = \Prob_Q[R(x, y) = 1 \mid x]$, the group fails to be mixed only when all $G$ answers succeed (probability $r_Q(x)^G$) or all $G$ fail (probability $(1 - r_Q(x))^G$), so
\begin{equation}
  a_Q(x) = \Prob_Q(\mathcal{A} \mid x) = 1 - r_Q(x)^G - (1 - r_Q(x))^G .
  \label{eq:mixed}
\end{equation}
Notice that a higher overall mixed-group rate does not guarantee better training signal. Consider two prompts with $G = 6$: Model~A has pass rates $(50\%, 1\%)$ on the two prompts, while Model~B has pass rates $(1\%, 50\%)$. Both models have the exact same average mixed-group probability, yet Model~A obtains nearly all of its reward comparisons from Prompt~1 while Model~B obtains them from Prompt~2. For prompts drawn from task distribution $D$, the \emph{distribution of prompts with mixed rewards} is
\begin{equation}
  D_Q^{\mathrm{mixed}}(x) = \frac{D(x)\, a_Q(x)}{\E_{x' \sim D}[a_Q(x')]} .
  \label{eq:active_dist}
\end{equation}
Because $a_Q(x)$ peaks at $r_Q(x) = 1/2$, a weaker proposer can even produce \emph{more} mixed groups overall while shifting $D_Q^{\mathrm{mixed}}$ away from the target policy's prompts: it can fail completely on difficult prompts ($r_Q(x) \approx 0$) while generating mixed groups on easier prompts the target model has already mastered ($r_P(x) \approx 1$).

Post-hoc importance weighting adjusts completed answers after generation \citep{yao2025tis}. Weighting each answer individually already introduces group-level bias \citep{he2026s3r}, yet even a post-hoc estimator using exact joint group importance ratios to remove all bias obeys a universal variance-bias floor governed by $a_Q$. Let $Z$ be a vector gradient estimator (in any inner-product space) with finite second moment estimating a nonzero target update $\mu$, and let $\beta = \|m - \mu\| / \|\mu\|$ measure its relative bias where $m = \E[Z]$.

\begin{theorem}[Sharp variance-bias floor of rare mixed groups]
\label{thm:floor}
Suppose $Z = 0$ almost surely on $\mathcal{A}^c$ and $a_Q = \Prob(\mathcal{A}) > 0$. Then
\begin{equation}
  \frac{\Var(Z)}{\|\mu\|^2}
  \ge \left(\frac{1}{a_Q} - 1\right)(1 - \beta)^2.
  \label{eq:bound}
\end{equation}
For every $\beta \ge 0$, \eqref{eq:bound} is tight at $Z = \frac{(1 - \beta)\mu}{a_Q}\ind_{\mathcal{A}}$; if $a_Q = 0$, no unbiased estimator exists.
\end{theorem}

\begin{proof}
Since $Z = 0$ on $\mathcal{A}^c$, $\E[Z \mid \mathcal{A}] = m / a_Q$. Jensen on $\|v\|^2$ gives $\E\|Z\|^2 \ge \|m\|^2 / a_Q$; subtracting $\|m\|^2$ yields $\Var(Z) \ge (a_Q^{-1} - 1)\|m\|^2$, and the reverse triangle inequality gives $\|m\| \ge |\|\mu\| - \|m - \mu\|| = |1 - \beta|\|\mu\|$. Substitution verifies equality at $Z = \frac{(1 - \beta)\mu}{a_Q}\ind_{\mathcal{A}}$.
\end{proof}

When only $5\%$ of groups are mixed ($a_Q = 0.05$), an unbiased post-hoc estimator must average $20\times$ the target update on mixed groups to offset the $95\%$ zero groups, forcing relative variance at least $19$. This floor limits clipping defenses \citep{yao2025tis,ling2025icepop,li2026grace}: as $a_Q \to 0$, keeping variance bounded forces $\beta \to 1$, stabilizing updates only by suppressing learning signal (a finite-budget $n$-group MSE bound appears in \cref{app:proofs}).

Even tiny single-token differences can cause exponential post-hoc sample cost. Measure per-token difference by total variation (TV) distance $\TV(p, q) = \frac{1}{2}\sum_i |p_i - q_i|$ ($0$ when identical, $1$ when disjoint). Consider a length-$H$ binary sequence rewarded iff at least one token is $1$, where the target outputs $1$ with probability $1/H$ per step and the proposer with $2^{-H}/H$: single-token TV is under $1/H$, yet target success approaches $1 - e^{-1} \approx 63.2\%$ while proposer success vanishes as $2^{-H}$.

\begin{corollary}[Exponential separation]
\label{cor:separation}
For any $G \ge 2$, block width $B \ge 1$, and horizon $H \ge 2$, the task $(P_H, Q_H)$ above has vanishing single-token mismatch $\delta_H = \TV(P_{H,t}, Q_{H,t}) < 1/H$ such that: (i) width-$B$ coupling incurs extra waste $w_H \le (B - 1)\delta_H \to 0$, replaces $\E[N_{\mathrm{replace}}] = H\delta_H = 1 - 2^{-H} < 1$ token per answer in expectation, and attains $O(1)$ relative variance in one group; (ii) any estimator returning zero when none of $n$ independent rollout groups is mixed needs $n \ge 2^H / ((1 + 4C)G)$ groups for relative bias $\beta \le 1/2$ and relative variance $\le C$ (proof and caveats in \cref{app:proofs}).
\end{corollary}

Thus a model's usefulness for generating complete RL answers can separate dramatically from its usefulness as a local token proposer. Can we exploit this local proposal quality while preserving the training distribution?

\section{SAKI-RL: Decoupled Sampling-Time Alignment}
\label{sec:method}

To separate rollout computation from the training data distribution, we distinguish three next-token distributions over a shared vocabulary $\mathcal{V}$ of size $V$: the \emph{proposer distribution} $Q$ run by the rollout engine, the \emph{verifier distribution} $\Pv$ produced by a causal verifier pass, and the \emph{trainer distribution} $\Ptrain$ differentiated by the RL loss.

\subsection{Sampling-Time Distribution Control}

At each position, SAKI-RL converts a candidate drawn from a proposal $W$ (full $Q$ or sparse $\Qs$ below) into an exact draw from $\Pv$ via accept-or-resample coupling \citep{leviathan2023fast,chen2023accelerating,dai2026speculative}, committing each token $i \in \mathcal{V}$ with exact probability
\begin{equation}
  \underbrace{\min\{\Pv(i), W(i)\}}_{\text{accept}}
  + \underbrace{(\Pv(i) - W(i))_+}_{\text{resample}}
  = \Pv(i).
  \label{eq:exact}
\end{equation}
Overlapping probability mass is kept directly, and remaining target mass is filled by resampling, recovering $\Pv$ regardless of how $Q$ was computed.

Call $\Pv$ \emph{prefix-invariant} if $\Pv(\cdot \mid x, y_{<t})$ depends only on the committed prefix $(x, y_{<t})$, not on earlier rejections, block boundaries, or batch composition. Whenever $\Pv$ is prefix-invariant and matches $\Ptrain$, the local identity \eqref{eq:exact} lifts to the entire RL trajectory.

\begin{proposition}[Training distribution independent of the proposer]
\label{prop:drafter_inv}
Suppose at every update step $t$, the verifier is prefix-invariant with $\Pv = \Ptrain(\theta_t)$, and prompt scheduling, rewards, group formation, and optimizer updates do not depend on rejection history or completion time. Then for any sequence of proposers $Q_t$, the joint distribution of training parameters $(\theta_0, \dots, \theta_T)$ under SAKI-RL equals that of direct sampling from $\Ptrain$.
\end{proposition}
\noindent\emph{Proof.} By induction on $t$: given $\theta_t$, exact token-level coupling draws each response group from $\Ptrain(\theta_t)$ identically to direct sampling, and completion-independent batching preserves the transition kernel. \hfill$\square$

Under \cref{prop:drafter_inv}, proposal mismatch changes from a correctness hazard into an engineering optimization over rejection rate, verification compute, and communication. Matching training distributions means identical probability laws over trajectories (not bitwise-identical weights), and completion-independent batching avoids bias toward shorter responses. \Cref{alg:wave} executes this coupling across width-$B$ candidate blocks so the verifier scores $B$ positions in one parallel causal pass.

\begin{figure*}[t]
  \centering
  \begin{tikzpicture}[
  x=0.88cm, y=1cm,
  font=\footnotesize,
  brace/.style={decorate, decoration={brace, amplitude=4.5pt, raise=2pt}, draw=black!80, line width=0.55pt},
  arr/.style={-{Latex[length=1.7mm,width=1.05mm]}, draw=sakiblue, line width=0.75pt}
]
  % Main 0..16 ticket ruler
  \draw[line width=0.65pt, black!85] (0, 0) -- (16, 0);

  % Unit ticks (0..16) and taller interval-boundary ticks
  \foreach \i in {0,...,16} {
    \draw[line width=0.45pt, black!70] (\i, -0.09) -- (\i, 0.09);
  }
  \foreach \b in {0, 5, 9, 15, 16} {
    \draw[line width=0.75pt, black] (\b, -0.15) -- (\b, 0.17);
  }

  % Ticket indices 0..15 centered in each unit cell
  \foreach \i in {0,...,15} {
    \node[font=\scriptsize, text=black!65] at (\i+0.5, -0.32) {\i};
  }

  % Stride-4 (D = 4) block separators
  \foreach \s in {4, 8, 12} {
    \draw[densely dotted, black!35, line width=0.45pt] (\s, -1.18) -- (\s, -0.48);
  }

  % Top braces showing proposal distribution Q intervals
  \draw[brace] (0.04, 0.22) -- (4.96, 0.22)
    node[midway, above=6pt, font=\footnotesize] {$A\;(\tfrac{5}{16})$};
  \draw[brace] (5.04, 0.22) -- (8.96, 0.22)
    node[midway, above=6pt, font=\footnotesize] {$B\;(\tfrac{4}{16})$};
  \draw[brace] (9.04, 0.22) -- (14.96, 0.22)
    node[midway, above=6pt, font=\footnotesize] {$C\;(\tfrac{6}{16})$};
  \draw[brace] (15.04, 0.22) -- (15.96, 0.22)
    node[midway, above=6pt, font=\footnotesize] {$D\;(\tfrac{1}{16})$};

  % Stride-4 residue grid S = 1: tickets 1, 5, 9, 13
  \foreach \idx/\j/\tok in {1/0/A, 5/1/B, 13/3/C} {
    \fill[black!85] (\idx+0.5, 0) circle (1.7pt);
    \draw[black!55, line width=0.45pt] (\idx+0.5, -0.48) -- (\idx+0.5, -0.82);
    \node[below=1pt, font=\scriptsize, align=center] at (\idx+0.5, -0.82)
      {$j{=}\j \mapsto \tok$};
  }

  % Drawn ticket U = 9 (j = 2, token C) highlighted in single accent color
  \fill[sakiblue] (9.5, 0) circle (2.4pt);
  \draw[arr] (9.5, -0.48) -- (9.5, -0.86);
  \node[below=1pt, font=\scriptsize\bfseries, text=sakiblue, align=center] at (9.5, -0.86)
    {$U{=}9\;(j{=}2 \mapsto C,\;\text{drawn})$};

  % Left row annotations
  \node[anchor=east, font=\footnotesize\bfseries] at (-0.35, 0.56) {Proposal $Q$};
  \node[anchor=east, font=\footnotesize, text=black!75] at (-0.35, -0.14) {Tickets $u$};
  \node[anchor=east, font=\footnotesize\bfseries, text=sakiblue] at (-0.35, -1.04) {Grid $\Qs$ ($S{=}1$)};
\end{tikzpicture}
  \caption{\textbf{Ticket reuse for sparse exact verification ($N = 16, K = 4, D = 4$).} Random integer $U = 9 = 2 \cdot 4 + 1$ draws $C$; conditioning on the stride-$4$ residue class $S = 1$ isolates tickets $\{1, 5, 9, 13\}$ and defines $\Qs = (\frac{1}{4}, \frac{1}{4}, \frac{2}{4}, 0)$ with $\E_S[\Qs] = q$, keeping the draw unchanged while omitting $D$.}
  \label{fig:ticket}
\end{figure*}
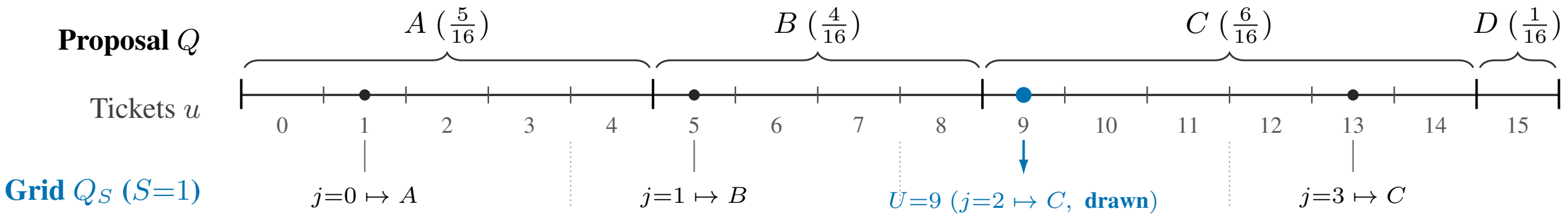

\begin{algorithm}[t]
  \caption{SAKI-RL block-verification pass (width $B$).}
  \label{alg:wave}
  \small
  \begin{enumerate}[leftmargin=1.4em,itemsep=1pt,topsep=2pt]
    \item \textbf{Propose:} From prefix $y_{<t}$, sample $B$ candidate tokens $x_{1:B}$ from $Q$ and send $W_l$ (full $Q$ or sparse $\Qs$ from \cref{sec:grid}) for $l = 1,\dots,B$.
    \item \textbf{Verify:} Run one causal verifier forward pass on $x_{1:B}$ with cached KV states to obtain $\Pv(\cdot \mid x, y_{<t}, x_{<l})$ (and optionally $\Pv(\cdot \mid x, y_{<t}, x_{1:B})$).
    \item \textbf{Couple:} For $l = 1,\dots,B$, accept $x_l$ with prob.\ $\min(1, \Pv(x_l)/W_l(x_l))$; on first rejection, sample $x^\star$ from $(\Pv - W_l)_+$, commit $x^\star$, discard $x_{l+1:B}$, and stop. If all $B$ pass, optionally commit one bonus token from $\Pv(\cdot \mid x, y_{<t}, x_{1:B})$.
    \item \textbf{Rollback:} Trim proposer and verifier KV caches to the last committed token and continue.
  \end{enumerate}
\end{algorithm}

\paragraph{Who determines the generated data?}
Exact on-policy training involves two checks: \eqref{eq:exact} matches committed outputs to $\Pv$, while $\Pv \approx \Ptrain$ governs fidelity to the trainer forward pass. To test directly that outputs follow the verifier, we held a fixed vLLM INT4 proposer constant on Qwen2.5-1.5B ($17.5\%$ standalone pass) and switched only the BF16 verifier backend from \texttt{HF eager} to \texttt{HF SDPA}: SAKI-RL's pass rate shifted from $24.0\%$ to $44.8\%$ ($+20.8$ pp), matching direct BF16's shift from $22.9\%$ to $43.5\%$ ($+20.6$ pp; \cref{tab:follow}). Across audited positions, standard \texttt{HF SDPA} and paged \texttt{FA3} verifiers remain within $0.4\%$--$0.8\%$ TV of unpadded \texttt{HF SDPA} training (versus $10.47\%$ for vLLM INT4), while sharing batch-invariant kernels \citep{zhong2026vexact} yields bitwise-identical logits on all audited positions (\cref{app:audit}). Finite-precision integer target discretizations used for exact replay are detailed in \cref{app:proofs,app:audit}.

\subsection{Sparse Verification Without Full-Vocabulary Transfer}
\label{sec:grid}

Accepting a candidate in \eqref{eq:exact} requires only one scalar probability, whereas resampling from $(\Pv - Q)_+$ after a rejection requires the entire proposal vector $q$ ($> 1.22$ MB per token for $V = 152{,}064$). Across decoupled serving and training workers, shipping full vectors would overwhelm bandwidth.

To avoid full-vocabulary transfers without altering the proposer's sample, we reuse the randomness that drew the candidate (\cref{fig:ticket}). Discretize $q$ into $N$ uniform integer tickets (\cref{app:proofs}) and sample token $x$ by drawing a uniform ticket $U \in \{0, \dots, N - 1\}$ landing in token interval $I_x$. For grid size $K \mid N$ (e.g., $K = 4096$) and stride $D = N / K$, write $U = J D + S$, where $J \in \{0, \dots, K - 1\}$ and $S \in \{0, \dots, D - 1\}$ are independent and uniform. Conditioning on the $K$ tickets sharing remainder $S$ defines a sparse distribution supported on at most $K$ tokens:
\begin{equation}
  \Qs(i) = \frac{1}{K}\sum_{j=0}^{K-1} \ind\{j D + S \in I_i\},
  \label{eq:grid}
\end{equation}
with $\E_S[\Qs] = q$. Given $S$, the already-drawn token $x$ remains a valid draw from $\Qs$, so $x$ is never changed, while \eqref{eq:exact} commits tokens from $\Pv$ exactly (omitted tokens such as $D$ enter through $(\Pv(D) - 0)_+$).

Replacing $q$ with any unbiased sparse vector $W$ before observing target $p$ adds expected rejection $\Delta(p, W) = \E[\TV(p, W)] - \TV(p, q) \ge 0$. Among all unbiased $1/K$-grid representations preserving $Q$, $\Qs$ is simultaneously optimal for every unknown target:

\begin{theorem}[Optimality and payload of $\Qs$]
\label{thm:grid}
Fix $q \in \Delta^{V-1}$ and $K \mid N$, and let $\mathcal{W}_K(q) = \{W \in \Delta^{V-1} : K W \in \mathbb{Z}_{\ge 0}^V,\; \E[W] = q\}$ be the set of unbiased $1/K$-grid distributions on the probability simplex $\Delta^{V-1}$. (1) Over $\mathcal{W}_K(q)$, $\Qs$ simultaneously minimizes expected extra rejection $\Delta(p, W)$ for every unknown target $p \in \Delta^{V-1}$. (2) Under 1-RTT framing ($16$ B header plus $6$ B per nonzero entry), expected payload is $16 + 6 \sum_{i=1}^V \min(1, K q_i)$ bytes per proposed token.
\end{theorem}

With the optional bonus disabled, $\Qs$ also stochastically minimizes the number of fixed-width verification passes per answer within $\mathcal{W}_K(q)$ (\cref{app:proofs}). Stratified grids originate in particle filtering \citep{douc2005resampling}; here they turn one random ticket into an exact sparse packet without altering $Q$.

\section{Recovering Target Training Data from Weak Proposers}
\label{sec:learning}

We test how much value a weak proposer retains under SAKI-RL in full-parameter Qwen2.5-7B-Instruct \citep{qwen25} GRPO on a single NVIDIA H800 PCIe GPU. All five conditions run three paired rollout seeds of $16$ update opportunities with $4$ prompts per opportunity ($3 \times 16 \times 4 = 192$ groups) and $6$ responses per prompt ($192 \times 6 = 1{,}152$ responses per condition), using the same $64$ MATH Level 3--5 prompts \citep{hendrycks2021math} in identical order (disjoint from evaluation sets; cap $384$, $T = 1.0$, learning rate $10^{-6}$, reversed TIS-2/SAKI-RL order on Seed~1; prompt selection in \cref{app:training}).

All conditions share the same integrated trainer (\texttt{vLLM 0.21.0} V1 \texttt{FA3} serving with zero-copy BF16 weight sharing into unpadded \texttt{HF SDPA} gradient updates, GPU FP32 master weights, pinned-host exact AdamW, and the identical two-level integer target law; full hyperparameters in \cref{app:training}). \emph{Direct} samples from the live 7B BF16 policy. \emph{TIS-2} generates answers directly from a frozen proposer (1.5B or 0.5B BF16) and scales each token's gradient by a detached \emph{per-token} clipped marginal ratio $\min(2, p/q)$ (distinct from the idealized joint group ratio in \cref{sec:signal}), skipping 7B scoring on zero-advantage groups. \emph{SAKI-RL} uses the same frozen proposer with $\Qs$ ($K = 4096$) and each proposer's pilot-selected block width ($B = 5$ for 1.5B, $B = 4$ for 0.5B). SAKI-RL and direct sampling use the same GRPO objective with unit token weights ($\omega_{it} = 1$): proposal probabilities enter verification but never weight the policy gradient. Checkpoints are evaluated greedily on GSM8K \citep{cobbe2021gsm8k} and MATH-500 \citep{lightman2023lets} (\cref{app:training}).

\begin{table}[t]
  \centering
  \caption{Generation-proposal separation in three-seed 7B GRPO on H800 ($192$ groups / $1{,}152$ answers per proposer; each uses its tuned block width $B{=}5$ for 1.5B, $B{=}4$ for 0.5B).}
  \label{tab:proposer_cmp}
  \small
  \setlength{\tabcolsep}{4pt}
  \resizebox{\columnwidth}{!}{%
  \begin{tabular}{lccc}
    \toprule
    Metric & 1.5B & 0.5B & $\Delta$ \\
    \midrule
    Standalone pass rate (TIS-2) & 26.39\% & 10.16\% & $-16.23$ pp \\
    Proposal token retention$^\dagger$ & 82.25\% & 79.35\% & $-2.90$ pp \\
    Rollout time / step & 2.484 s & \textbf{1.900 s} & $\mathbf{-23.5\%}$ \\
    \bottomrule
  \end{tabular}}
  \vspace{1pt}
  {\scriptsize $^\dagger$Accepted proposal tokens divided by all proposed tokens (excluding replacements and bonus tokens).}
\end{table}

\begin{table*}[t]
  \centering
  \caption{Three-seed paired full-parameter Qwen2.5-7B GRPO on H800 ($192$ groups, $1{,}152$ answers, $48$ update opportunities per condition), ordered around Direct 7B to compare reward-group counts against the target distribution. Production time averages 16 fixed opportunities excluding startup, separate replay audits, snapshot writes, and evaluation (\cref{tab:app_h800_wall}).}
  \label{tab:learn}
  \small
  \setlength{\tabcolsep}{4.0pt}
  \resizebox{\textwidth}{!}{%
  \begin{tabular}{lccccccccc}
    \toprule
    Condition (proposer $\to$ 7B) & Wrong & Mixed & Right & Correct & Updates & Rollout/step & Prod.\ (16) & Verif.\ TV & Macro $\pm$ SD \\
    \midrule
    TIS-2 (0.5B BF16) & 137 & 54 & 1 & 117 (10.2\%) & 31 & 0.682 s & 48.33 s & \textendash & $73.80 \pm 1.96\%$ \\
    SAKI-RL (0.5B BF16, $B{=}4$) & 60 & 63 & 69 & 621 (53.9\%) & 39 & 1.900 s & 67.48 s & 0.55\% & $73.40 \pm 0.61\%$ \\
    \midrule
    \textbf{Direct (7B BF16)} & \textbf{51} & \textbf{69} & \textbf{72} & \textbf{649 (56.3\%)} & \textbf{40} & \textbf{3.658 s} & \textbf{98.01 s} & \textendash & $\mathbf{74.38 \pm 1.20\%}$ \\
    \midrule
    SAKI-RL (1.5B BF16, $B{=}5$) & 63 & 72 & 57 & 572 (49.7\%) & 45 & 2.484 s & 83.08 s & 0.44\% & $73.69 \pm 0.52\%$ \\
    TIS-2 (1.5B BF16) & 90 & 91 & 11 & 304 (26.4\%) & 45 & 1.286 s & 68.38 s & \textendash & $74.51 \pm 0.94\%$ \\
    \bottomrule
  \end{tabular}}
\end{table*}

\paragraph{Generation-proposal separation in real training.}
\Cref{tab:proposer_cmp} provides our central empirical test. Shrinking the frozen proposer from 1.5B to 0.5B cuts standalone math-solving accuracy by $16.23$ percentage points. Yet proposal token retention under SAKI-RL drops by only $2.90$ percentage points, and per-step rollout time falls by $23.5\%$ under each proposer's tuned block width.

\begin{figure*}[t]
  \centering
  \includegraphics{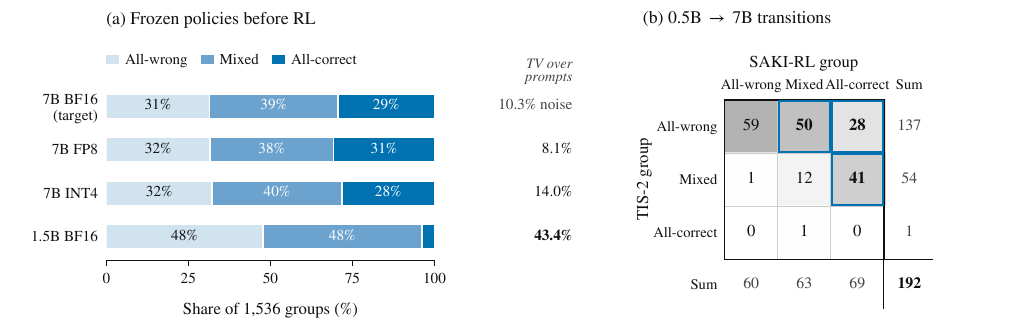}
  \caption{\textbf{Rollout mismatch and reward-group recovery (64 MATH L3--5 prompts).} (a) Outcome-group shares across $36{,}864$ draws from frozen policies before RL ($1{,}536$ groups/model), where 1.5B has a higher mixed share than 7B BF16 ($48\%$ vs.\ $39\%$). The right column reports TV between each policy's mixed-reward prompt distribution $\widehat{D}_Q^{\mathrm{mixed}}$ and 7B BF16, alongside 7B BF16's split-half noise ($10.3\%$). (b) Matched prompt-level transitions across three-seed 0.5B $\to$ 7B training ($192$ groups), with marginal sums.}
  \label{fig:groups}
\end{figure*}

\paragraph{Recovering the target reward-group composition.}
\Cref{tab:learn} shows that SAKI-RL moves reward-group counts toward Direct 7B ($51$ all-wrong, $69$ mixed, $72$ all-correct) regardless of the direction of mismatch. With 0.5B proposals, SAKI-RL \emph{raises} mixed groups from $54$ to $63$ (and updates from $31$ to $39$); with 1.5B proposals, it \emph{lowers} mixed groups from $91$ to $72$. Across all six seed-proposer pairs, all three counts are strictly closer to Direct under SAKI-RL than under TIS-2 (\cref{app:training}), matching \cref{prop:drafter_inv}. Total mixed-group counts also differ from which prompts supply mixed signal \eqref{eq:active_dist}: under 0.5B proposals, TIS-2 yields $54$ mixed groups and SAKI-RL yields $63$, yet only $12$ prompt-seed pairs are mixed under both (\cref{fig:groups}(b)).

\paragraph{Prompt-level transitions.}
Across frozen policies before RL (\cref{fig:groups}(a), $36{,}864$ draws), 1.5B shifts $\widehat{D}_Q^{\mathrm{mixed}}$ by $43.4\%$ TV relative to 7B BF16, over four times the split-half noise floor, whereas quantized 7B models stay close to the noise floor. \Cref{fig:groups}(b) tracks matched prompt-seed pairs in three-seed 0.5B\,$\to$\,7B training: out of $137$ pairs where all six TIS-2 answers failed, SAKI-RL turns $50$ into mixed groups and $28$ into all-correct groups, while shifting $41$ of $54$ mixed groups to all-correct (1.5B matrix in \cref{app:training}).

\paragraph{Training efficiency and accuracy check.}
Over $16$ fixed update opportunities (actual update counts in \cref{tab:learn}), SAKI-RL reduces production training time relative to Direct 7B by $31.2\%$ with the 0.5B proposer and by $15.2\%$ with 1.5B. Under 0.5B, SAKI-RL reduces rollout time by $48.1\%$, and rollout accounts for $92.1\%$ of the total training time saved. TIS-2 takes less raw wall time because it skips 7B verification and target scoring on uniform-reward groups. Full timing breakdowns including replay audits, startup, snapshots, and evaluation appear in \cref{tab:app_h800_wall}.

Across three seeds, held-out macro accuracy averaged $73.40\%$ and $73.69\%$ with the 0.5B and 1.5B proposers, respectively, compared with $74.38\%$ for direct 7B sampling (\cref{tab:learn}). Full per-task breakdowns, paired bootstrap intervals, and a separate preregistered 1.5B direct-sampling control appear in \cref{app:training}.

\section{Optimizing Rollout Compute Under a Fixed Training Distribution}
\label{sec:systems}

When the training distribution is fixed by exact verification and completion-independent scheduling (\cref{prop:drafter_inv}), the target policy fixes the expected active prompt rate $a_P$ and total output tokens per group $\ell_P$. Changing the proposer then affects only the cost per output token $c_{\mathrm{SAKI}}(Q)$, so mixed groups per unit time simplify to
\begin{equation}
  \begin{gathered}
    Y_{\mathrm{SAKI}}(Q) = \frac{a_P}{\ell_P \, c_{\mathrm{SAKI}}(Q)}, \\
    \text{giving}\quad Q^\star \in \arg\min_Q c_{\mathrm{SAKI}}(Q)
  \end{gathered}
  \label{eq:cost_opt}
\end{equation}
whenever $a_P > 0$. Designing a rollout engine therefore becomes a pure cost-minimization problem over communication, verification block width, and proposer choice.

\paragraph{Sparse communication.}
When a proposer and verifier run as separate workers, shipping a full vocabulary distribution requires more than $1.22$ MB per proposed token for $V = 152{,}064$. Under \cref{thm:grid}, $\Qs$ compresses this packet to $16 + 6 \sum_i \min(1, K q_i)$ bytes in 1-RTT while keeping the candidate draw unchanged. In our H800 \texttt{vLLM 0.21.0} V1 runtime ($K = 4096$, 0.5B\,$\to$\,7B), run-length encoding of the sorted conditional grid uses $143.86$ B per proposed token, and packing, a host-local Unix-socket worker round trip, and unpacking take $0.014$ ms per proposed token (\cref{app:systems}).

\paragraph{Block-width cost law.}
Because a causal verifier scores all $B$ proposed tokens in one parallel forward pass, wider blocks amortize verification compute while discarding more candidates upon rejection. Under per-token rejection rate $\delta$ \citep{dai2026speculative}, a no-bonus width-$B$ pass commits $L_B(\delta) = \sum_{j=0}^{B-1}(1 - \delta)^j$ tokens in expectation, yielding
\begin{equation}
  \widehat{c}_B = \frac{B g_Q + v_B}{L_B(\delta)} + c_{\mathrm{corr}},
  \label{eq:cost}
\end{equation}
where $g_Q$, $v_B$, and $c_{\mathrm{corr}}$ are proposal, verification, and protocol times. Across $12$ held-out 7B configurations on H800 (four proposers across $B \in \{2, 4, 8\}$), \eqref{eq:cost} achieves $r = 0.974$ ($7.9\%$ mean absolute relative error) and selects the exact optimal width for all four proposers (\cref{app:systems}).

\begin{figure*}[t]
  \centering
  \includegraphics{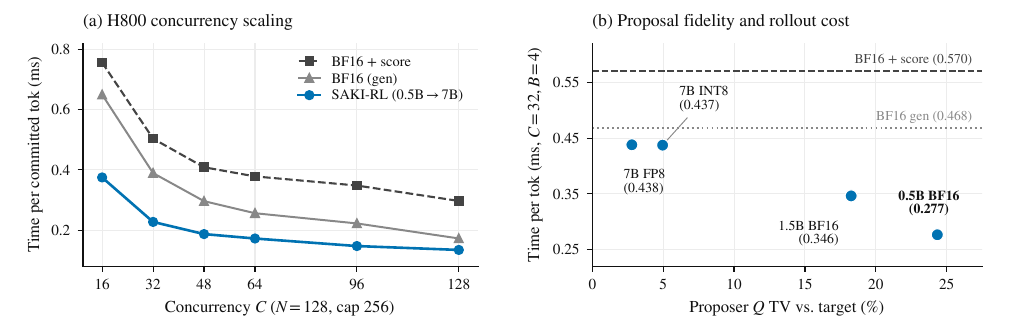}
  \caption{\textbf{Single-GPU H800 PCIe verified rollout cost (\texttt{vLLM 0.21.0} V1, median of 3 runs on new seeds).} (a) Time per committed token vs.\ concurrency ($N{=}128$, cap $256$) for 0.5B\,$\to$\,7B SAKI-RL (returning verifier log-probabilities) against native BF16 generation and BF16 plus standalone \texttt{HF SDPA} scoring. (b) Verified rollout cost vs.\ proposer TV against unpadded \texttt{HF SDPA} for four discrete proposers at fixed target 7B, $C{=}32$, $B{=}4$ ($N{=}48$, cap $128$): the cheapest proposer has the largest mismatch, with 0.5B reducing verified cost by $36.8\%$ relative to 7B FP8. Horizontal lines mark BF16 baselines.}
  \label{fig:systems}
\end{figure*}

\paragraph{Single-GPU serving on H800 and A800.}
We integrate SAKI-RL into a single-GPU continuous-batched \texttt{vLLM 0.21.0} V1 engine with independent paged KV pools, CUDA graphs, an \texttt{FA3} verifier, and exact KV rollback (\cref{alg:wave} with bonus tokens), returning verifier log-probabilities directly alongside committed tokens (excluding startup, graph capture, replay audits, and optimizer updates). On H800 PCIe, throttled FP64 throughput initially made the FP64 decision kernel a bottleneck; switching to a deterministic FP32-exponentiated two-level integer target law cut decision time by $4.1\times$ and lowered end-to-end time per committed token by $12.7\%$ (mean TV $4.61 \times 10^{-8}$ relative to FP64 \texttt{CDF53}; hardware microbenchmarks and ablations in \cref{app:systems}).

\Cref{fig:systems}(a) evaluates 0.5B\,$\to$\,7B on GSM8K prompts ($N{=}128$, cap $256$, $T{=}1.0$, 3 runs; widths $B^\star \in \{3, 4, 5\}$ chosen on a separate tuning seed). Across six concurrencies ($C = 16$ to $128$), SAKI-RL reduces time per committed token by $50.4\%$--$57.7\%$ relative to BF16 plus standalone scoring and by $22.1\%$--$42.3\%$ against unscored BF16 generation. \Cref{fig:systems}(b) compares four discrete proposers at fixed $C{=}32, B{=}4$ ($N{=}48$, cap $128$). The cheapest proposer exhibits the largest distributional mismatch, demonstrating the value of selecting proposers by verified rollout cost: replacing 7B FP8 with 0.5B BF16 reduces verified cost by $36.8\%$ despite an almost ninefold increase in proposer TV. Scaling the target to Qwen2.5-14B with the same 0.5B proposer ($C{=}32, B{=}4$) reduces time per committed token by $58.6\%$ versus BF16 plus scoring and by $48.9\%$ versus unscored BF16.

A matching \texttt{vLLM 0.6.6.post1} integration on A800 SXM4 (using FP64 \texttt{CDF53}) reproduces the 0.5B\,$\to$\,7B gains, cutting time per committed token by $52.3\%$ at $C{=}32$ and $57.2\%$ at $C{=}64$ versus BF16 plus scoring. Across all $174$ timed H800 runs, tokens and log-probabilities matched independent repeats with zero replay failures ($\max|\Delta \log p| = 2.21 \times 10^{-6}$, verifier TV $0.41\%$--$0.81\%$). Complete H800 and A800 tables (including exact per-point values and tuned native vLLM baselines), cap-$512$ runs, and replay totals appear in \cref{app:systems}.

\section{Related Work, Scope, and Conclusion}
\label{sec:related}

\paragraph{Handling train-inference mismatch in RL.}
Recent RL systems reduce floating-point and reduction drift between serving and training engines via matched or batch-invariant kernels \citep{he2025nondeterminism,zhong2026vexact,zhang2026tbik,xin2026detent,bai2026vllm,zhu2026unimatch} and accelerate weight synchronization to shrink staleness \citep{lmsys2026p2p}. Post-hoc methods retain mismatched rollouts and adjust updates afterward using importance-weight clipping, masking, trajectory rejection, or refresh-cadence control \citep{yao2025tis,ling2025icepop,chen2026jackpot,li2026origin,li2026grace}. SAKI-RL complements both lines by shifting distribution control into sampling time, so \cref{thm:floor,cor:separation} no longer bind the proposer choice while kernel alignment is needed only at the verifier.

\paragraph{Exact sampling and distributed verification.}
NeMo RL \citep{iso2026nemorl} and S$^3$R \citep{he2026s3r} integrate multi-token serving and verification into RL rollouts, building on exact accept-or-resample coupling \citep{leviathan2023fast,chen2023accelerating,dai2026speculative}, while distributed verification schemes reduce cross-worker overhead via altered proposals, extra round trips, or weight replication \citep{zheng2025tslt,yang2026asymspec,shin2026disco}. SAKI-RL couples this mechanism with a single-round unbiased sparse protocol $\Qs$ that preserves the original draw and frames the result as an RL rollout architecture.

\paragraph{Scope and future directions.}
Our experiments establish the feasibility of verified rollouts in three-seed 7B GRPO training and single-GPU serving. Extending SAKI-RL to longer training horizons, larger models, and distributed deployments opens further opportunities for optimizing rollout computation. Improving numerical agreement between verification and training remains important for distributional fidelity.

\paragraph{Conclusion.}
Train-inference mismatch in RL reflects a coupling between rollout computation and the training data distribution. Because a model's ability to solve tasks completely can separate sharply from its value as a local token proposer, SAKI-RL separates these roles through sampling-time verification, proposer-invariant training guarantees, and the optimal sparse protocol $\Qs$. SAKI-RL allows the rollout engine to be optimized for computational efficiency while the training policy determines the distribution of generated data. This opens RL infrastructure to smaller models, lower precision, and approximate execution evaluated by verified serving cost.

\bibliography{references}
\bibliographystyle{icml2027}

\newpage
\appendix
\onecolumn
\crefalias{section}{appendix}
\crefalias{subsection}{appendix}
\section{Deferred Proofs, Block Protocol, and Counterexample}
\label{app:proofs}

\subsection{Block Execution, Exactness, and Full Proof of \texorpdfstring{\cref{thm:grid}}{Theorem 2}}

\paragraph{Integer finite law and block execution.}
Both engines share tokenizer IDs. In ascending ID order, valid logits are cast to FP64, softmaxed, cumulatively summed, scaled by $N = 2^{53}$, rounded to integers, enforced monotone, and capped at $N$; adjacent differences yield integer counts $q, p \in \mathbb{Z}_{\ge 0}^V$ (\texttt{CDF53}). In each wave, the drafter proposes $(x_1, \dots, x_B)$ from independent tickets $U_l \sim \mathrm{Uniform}\{0, \dots, N-1\}$ and sends either full counts or the sparse grid counts $m_i = D [K \Qs(i)]$. The verifier evaluates all $B$ causal prefixes in one pass, inspects $l = 1, \dots, B$ sequentially using fresh independent tickets $V_l \sim \mathrm{Uniform}\{0, \dots, m_{l, x_l} - 1\}$ (accepting iff $V_l < p_{l, x_l}$), and at the first rejection $l^\star$ samples a replacement from $(p_{l^\star} - m_{l^\star})_+$, discards proposals $l^\star + 1, \dots, B$, rolls back both KV caches to $l^\star$, and resumes with the replacement token as pending input (stopping on EOS or cap). When the optional bonus position is enabled and all $B$ proposals pass, the verifier commits one additional token sampled directly from $\Pv(\cdot \mid x, y_{<t}, x_{1:B})$ using an independent ticket; the same inductive prefix-invariance argument preserves the exact trajectory law of $\Pv$.

\paragraph{Deterministic FP32-exponentiated two-level integer target law (\texttt{CDF40}).}
On GPUs with throttled FP64 throughput (such as H800 PCIe), evaluating FP64 exponentials across the full vocabulary dominates decision time. Our tiled \texttt{CDF40} kernel partitions the $V = 151{,}665$ valid vocabulary IDs into $149$ contiguous tiles of $1{,}024$ tokens, shifts each tile by its maximum FP32 logit, evaluates deterministic FP32 $\exp_2$, and truncates $2^{30}$ times each local weight to an integer. Tile sums are then rescaled relative to the row maximum in FP32 and truncated to integers; two levels of exact integer half-up rounding assign every token an interval on a $2^{40}$ grid, shifted left by $13$ bits onto the same $2^{53}$ ticket grid. Because every operation is row-independent and purely deterministic, the resulting distribution is a well-defined finite verifier law with zero replay discrepancy against an independent two-limb integer reference, and achieves mean TV $4.61 \times 10^{-8}$ relative to FP64 \texttt{CDF53} across $2{,}158{,}838$ H800 verifier rows. Because a reached position cannot depend on unused future tickets, conditioning on the committed prefix and remainder $S_l$ makes the maximal-coupling identity hold at every step: accepted mass $\min(\Pv(i), \Qs(i))$ plus residual mass $(\Pv(i) - \Qs(i))_+$ equals $\Pv(i)$ for all $i \in \mathcal{V}$. Iterating along causal prefixes recovers the trajectory law of $\Pv$.

\paragraph{Expanded proof of \cref{thm:grid}.}
For any randomized sparse representation $W \in \mathcal{W}_K(q) \subseteq \Delta^{V-1}$, the candidate token is drawn conditionally as $X \mid W \sim W$. Marginalizing over $W$ preserves $X \sim q$ because $\E[W] = q$, and conditioning on $W$ gives per-step rejection probability $1 - \sum_i \min(p_i, W_i) = \TV(p, W)$ under \eqref{eq:exact}, yielding expected extra rejection $\Delta(p, W) = \E[\TV(p, W)] - \TV(p, q)$. Fix $q \in \Delta^{V-1}$ and $K$ dividing $N$ with $D = N/K$. Write $k_i = \lfloor K q_i \rfloor$, $b_i = k_i / K$, and $f_i = K q_i - k_i \in [0, 1)$. For each token $i$, its CDF interval $I_i$ of length $D(k_i + f_i)$ intersects the residue class $\{j D + S : j = 0, \dots, K - 1\}$ in $k_i + 1$ points for a fraction $f_i$ of offsets $S \in \{0, \dots, D - 1\}$ and in $k_i$ points otherwise. Hence $\Qs \in \Delta^{V-1}$, $K\Qs \in \mathbb{Z}_{\ge 0}^V$, and $\E_S[\Qs(i)] = q_i$, so $\Qs \in \mathcal{W}_K(q)$.
For any convex $\phi : \mathbb{R} \to \mathbb{R}$ and any integer-valued $K W_i$ with $\E[K W_i] = K q_i$, the unique affine chord $\ell$ through $(k_i, \phi(k_i))$ and $(k_i + 1, \phi(k_i + 1))$ satisfies $\phi(z) \ge \ell(z)$ for all $z \in \mathbb{Z}$ with equality on $\{k_i, k_i + 1\}$. Taking expectations gives $\E[\phi(K W_i)] \ge \ell(K q_i) = \E[\phi(K \Qs(i))]$ (and Jensen applies when $f_i = 0$). Setting $\phi_i(z) = \frac{1}{2K}|K p_i - z|$ and summing over $i$ proves Part~1.

To obtain the exact extra-rejection formula for $\Qs$, write $\TV(p, W) = 1 - \sum_i \min(p_i, W_i)$, so coordinate $i$ contributes $\Delta_i = \min(p_i, q_i) - \E_S[\min(p_i, \Qs(i))]$. Defining $t_i = \mathrm{clip}(K p_i - k_i, 0, 1)$, if $p_i \le b_i$ ($t_i = 0$) or $p_i \ge b_i + 1/K$ ($t_i = 1$), then $\min(p_i, \Qs(i))$ is either identically $p_i$ or identically $\Qs(i)$, giving $\Delta_i = 0$. When $p_i = b_i + t_i / K$ with $t_i \in [0, 1]$,
\[
  \Delta_i
  = \left(b_i + \frac{\min(f_i, t_i)}{K}\right)
  - \left[(1 - f_i) b_i + f_i \left(b_i + \frac{t_i}{K}\right)\right]
  = \frac{\min(f_i, t_i) - f_i t_i}{K},
\]
yielding the exact $p$-dependent identity $\Delta(p, \Qs) = \frac{1}{K}\sum_{i=1}^V (\min(f_i, t_i) - f_i t_i)$. Each summand rises linearly with slope $(1 - f_i)/K \ge 0$ on $[0, f_i]$ and falls with slope $-f_i/K \le 0$ on $[f_i, 1]$, attaining its unique maximum $f_i(1 - f_i)/K$ at $t_i = f_i$, i.e., simultaneously across all $i$ at $p = q$. For Part~2 of \cref{thm:grid}, $\Prob_S(\Qs(i) > 0) = \min(1, K q_i)$, yielding $16 + 6 \sum_i \min(1, K q_i)$ bytes per proposed token.

\paragraph{Non-separable multivariate counterexample.}
\Cref{thm:grid} applies to separable convex losses within $\mathcal{W}_K(q)$, not arbitrary multivariate losses. Take $V = 4$, $q = (\frac{1}{4}, \frac{1}{4}, \frac{1}{4}, \frac{1}{4})$, and $K = 2$. Under the natural order, $\Qs$ chooses $(\frac{1}{2}, 0, \frac{1}{2}, 0)$ or $(0, \frac{1}{2}, 0, \frac{1}{2})$ equally, giving $\E[(W_1 + W_3 - \frac{1}{2})^2] = \frac{1}{4}$. An alternative unbiased $1/2$-grid law choosing $(\frac{1}{2}, \frac{1}{2}, 0, 0)$ or $(0, 0, \frac{1}{2}, \frac{1}{2})$ achieves $W_1 + W_3 \equiv \frac{1}{2}$ and loss $0$.

\subsection{Finite-Budget MSE, Proof of \texorpdfstring{\cref{cor:separation}}{Corollary 1}, and Proof of \texorpdfstring{\cref{cor:waves}}{Corollary 2}}

\paragraph{Finite-budget relative MSE floor.}
Let $\bar{Z}_n = \frac{1}{n}\sum_{k=1}^n Z^{(k)}$ average $n$ i.i.d.\ per-group estimators satisfying \cref{thm:floor} with mixed-group rate $a \in (0, 1]$ and relative bias $\beta = \|\E[Z^{(1)}] - \mu\| / \|\mu\|$. By bias-variance decomposition and \eqref{eq:bound},
\[
  \frac{\E\|\bar{Z}_n - \mu\|^2}{\|\mu\|^2}
  = \beta^2 + \frac{\Var(Z^{(1)})}{n\|\mu\|^2}
  \ge \beta^2 + \frac{1 - a}{n a}(1 - \beta)^2
  \ge \frac{1 - a}{1 + (n - 1)a},
\]
with equality at $\beta^\star = (1 - a)/(1 + (n - 1)a)$. For example, at $n = 32$ and $a = 5\%$, this minimum relative MSE floor reaches $37.25\%$. Whenever $a_P > a_Q$, sampling-time alignment lowers this per-prompt MSE floor by moving the active rate from $a_Q$ to $a_P$; more generally, it restores the target prompt distribution $D_P^{\mathrm{mixed}}$ even when overall $a_P < a_Q$.

\paragraph{Proof of \cref{cor:separation} and scope caveats.}
Take $H$ independent Bernoulli tokens with $P_{H,t}(1) = \sigma(\theta) = 1/H$, $Q_{H,t}(1) = 2^{-H}/H$, and $R(y) = \ind\{\exists\, t : y_t = 1\}$. Then $\delta_H = (1 - 2^{-H})/H$, while $r_{P_H} = 1 - (1 - 1/H)^H \in (1 - e^{-1}, 3/4]$ gives $a_{P_H} = \Theta(1)$ and $\E[Z_P] = \Theta(1)$: specifically, for $M_i \sim \mathrm{Binomial}(H, 1/H)$ counting ones in response $i$, the shared-logit score is $M_i - 1$ with conditional mean $\E[M_i - 1 \mid R_i] = R_i / r_{P_H} - 1$, so the expected standardized group gradient per sample is $\E[(G - 1) s_R^2 / (G (s_R + 10^{-6}) r_{P_H})]$ (where $s_R$ is the sample standard deviation of $\{R_i\}$), which stays strictly positive as $H \to \infty$ because $a_{P_H} = \Theta(1)$. Moreover, the response-normalized target GRPO update $Z_P = \frac{1}{G}\sum_{i=1}^G A_i(M_i - 1)$ satisfies $\frac{1}{G}\sum_i A_i^2 \le 1$; Cauchy--Schwarz gives $\E[Z_P^2] \le \E[(M_i - 1)^2] = 1 - 1/H$, so $\Var(Z_P)/\|\E Z_P\|^2 = O(1)$. Maximal coupling rejects each committed token with probability $\delta_H$ \citep{dai2026speculative} and discards at most $B - 1$ drafts, giving $w_H \le (B - 1)\delta_H$. Under $Q_H$, $r_{Q_H} \le 2^{-H}$ and $a_{Q_H} \le G 2^{-H}$; across $n$ independent draft groups, the probability that at least one group is mixed obeys $a_n = 1 - (1 - a_{Q_H})^n \le n a_{Q_H}$, so \cref{thm:floor} with $\beta \le 1/2$ and relative variance $\le C$ requires $n \ge 1/((1 + 4C)a_{Q_H}) \ge 2^H / ((1 + 4C)G)$. \emph{Scope caveats:} token normalization scales $Z_P$ by $1/H$ without altering relative variance; $Q_{H,t}(1) = 2^{-H}/H$ uses unbounded mathematical precision (distinct from 53-bit \texttt{CDF53}); and the $2^H$ per-token likelihood ratio establishes existence, while \cref{sec:learning,sec:systems} test real models. \hfill$\square$

\paragraph{Full statement and proof of \cref{cor:waves}.}
\begin{corollary}[Fewest fixed-width verification waves]
\label{cor:waves}
Under \cref{alg:wave} with fixed block width $B$ and the optional bonus disabled, suppose both proposer and verifier conditionals depend only on the committed prefix and tickets across committed positions are independent. For every $W \in \mathcal{W}_K(q)$, the full-response wave count obeys $N_B(\Qs) \preceq_{\mathrm{st}} N_B(W)$, and $\E[N_B(\Qs)] - \E[N_B(Q)] \le \E_{Y \sim \Pv}[\sum_{t=1}^{|Y|} \Delta(p_t, Q_{S,t})]$.
\end{corollary}
\noindent\emph{Proof.} Under prefix-invariant $Q$ and $\Pv$ and independent tickets across committed positions, conditional on $(Y_{<t}, A_{<t})$ (where $A_s \in \{0, 1\}$ indicates acceptance at position $s$), \cref{alg:wave} commits token $Y_t \sim p_t(\cdot) = \Pv(\cdot \mid x, Y_{<t})$ independently of $A_{<t}$, and the conditional acceptance probability given $(Y_{\le t}, A_{<t})$ is $s_t(W_t; Y_{\le t}) = \E[\min(p_t(Y_t), W_t(Y_t))] / p_t(Y_t)$ whenever $p_t(Y_t) > 0$. Because stopping time $T = |Y|$ (EOS or length cap) is a deterministic function of $Y$, conditional on the full committed trajectory $Y = (y_1, \dots, y_T)$ the rejection indicators $R_t = 1 - A_t$ ($t = 1, \dots, T$) are mutually independent Bernoulli variables with $\Prob(R_t = 0 \mid Y) = s_t(W_t; Y)$.

Since $w \mapsto \min(p, w)$ is concave, Jensen's inequality gives $s_t(Q; Y) \ge s_t(\Qs; Y)$, and \cref{thm:grid}'s coordinatewise convex-order minimality gives $s_t(\Qs; Y) \ge s_t(W; Y)$ for every $W \in \mathcal{W}_K(q_t)$. Coupling rejection indicators via common uniforms $u_t \stackrel{\mathrm{i.i.d.}}{\sim} \mathrm{Uniform}[0, 1)$ as $R_t(\cdot) = \ind\{u_t > s_t(\cdot; Y)\}$ produces pathwise nested rejection sets $\mathcal{R}_Q \subseteq \mathcal{R}_{\Qs} \subseteq \mathcal{R}_W$. Under fixed block width $B$, interior rejections $\mathcal{R} \cap \{1, \dots, T - 1\}$ and endpoint $T$ partition $\{1, \dots, T\}$ into consecutive nonempty segments of lengths $L_1, \dots, L_m$, and the exact verification wave count is $N_B = \sum_{j=1}^m \lceil L_j / B \rceil$. Splitting any segment of length $x + y$ into $x, y \ge 1$ satisfies
\[
  \left\lceil \frac{x + y}{B} \right\rceil
  \le \left\lceil \frac{x}{B} \right\rceil + \left\lceil \frac{y}{B} \right\rceil
  \le \left\lceil \frac{x + y}{B} \right\rceil + 1.
\]
The lower inequality yields $N_B(\Qs) \le N_B(W)$ pathwise on the coupled space, proving $N_B(\Qs) \preceq_{\mathrm{st}} N_B(W)$. The upper inequality yields $0 \le N_B(\Qs) - N_B(Q) \le \sum_{t=1}^T (R_t(\Qs) - R_t(Q))$. Taking expectations via the tower property on the $Y_{<t}$-measurable event $\{T \ge t\}$,
\[
  \E[R_t(\Qs) - R_t(Q) \mid Y_{<t}]
  = \sum_{i \in \mathcal{V}} \Big(\min(p_t(i), q_t(i)) - \E_S[\min(p_t(i), Q_{S,t}(i))]\Big)
  = \Delta(p_t, Q_{S,t}),
\]
which sums to the upper bound in \cref{cor:waves}. \hfill$\square$

\section{Mismatch Audits and Verifier Alignment}
\label{app:audit}

\subsection{Seven-Model \texttt{HF SDPA} Audit and Verifier-Following Check}

\Cref{tab:app_audit_full} audits seven models anchored to \texttt{HF SDPA} BF16 on A800 (\texttt{torch 2.11.0+cu130}, \texttt{vllm 0.21.0}, \texttt{transformers 5.8.1}). Even matched BF16 engines show nonzero token-level TV across scales and architectures, while quantization substantially amplifies drift. Over the same 224-row 1.5B and 7B panels, \texttt{FP32 eager} and \texttt{FP32 SDPA} agree to $1.67 \times 10^{-6}$ and $1.44 \times 10^{-6}$ mean TV ($0$ top-1 flips), ruling out padding or masking bugs.

\begin{table}[htbp]
  \centering
  \caption{Full single-step TV audit on A800 (mean / max TV over 48 or 224 positions), anchored to \texttt{HF SDPA} BF16.}
  \label{tab:app_audit_full}
  \small
  \begin{tabular}{lcccc}
    \toprule
    Model (rows) & \texttt{eager} vs.\ \texttt{SDPA} & vLLM BF16 & vLLM INT8 & vLLM INT4 \\
    \midrule
    Qwen2.5-0.5B (48) & 2.60\% / 9.5\% & 1.36\% / 6.0\% & 6.43\% / 31.7\% & 35.24\% / 74.2\% \\
    Qwen2.5-1.5B (224) & 2.58\% / 95.3\% & 0.56\% / 8.1\% & 2.92\% / 35.8\% & 10.47\% / 73.1\% \\
    Qwen2.5-7B (224) & 7.97\% / 99.96\% & 0.33\% / 8.5\% & 2.50\% / 45.1\% & 6.17\% / 68.4\% \\
    Qwen2.5-32B (48) & 1.75\% / 3.9\% & 1.40\% / 3.3\% & \textendash & \textendash \\
    Llama-3.1-8B (48) & 1.53\% / 2.7\% & 1.61\% / 3.2\% & \textendash & \textendash \\
    OLMoE-1B-7B (48) & 1.94\% / 12.6\% & 2.06\% / 5.4\% & \textendash & \textendash \\
    Qwen3-30B-A3B (48) & 1.69\% / 19.4\% & 2.23\% / 22.3\% & \textendash & \textendash \\
    \bottomrule
  \end{tabular}
\end{table}

\begin{table}[htbp]
  \centering
  \caption{Verifier-following mechanism check on Qwen2.5-1.5B (32 GSM8K prompts, $T{=}1$, $B{=}8$, fixed vLLM INT4 proposer at $17.5\%$ standalone pass). Switching only the BF16 verifier backend shifts SAKI-RL alongside direct BF16.}
  \label{tab:follow}
  \small
  \begin{tabular*}{\textwidth}{@{\extracolsep{\fill}}lccc@{}}
    \toprule
    Sampling method & \texttt{HF eager} target & \texttt{HF SDPA} target & Shift ($\Delta$) \\
    \midrule
    Direct BF16 (target only) & 22.9\% ($88/384$) & 43.5\% ($167/384$) & $+20.6$ pp \\
    SAKI-RL (fixed INT4 proposer) & 24.0\% ($46/192$) & 44.8\% ($86/192$) & $+20.8$ pp \\
    \bottomrule
  \end{tabular*}
\end{table}

\subsection{Trainer Forward Alignment (\texorpdfstring{$\Ptrain$}{P\_train}) and Verifier Modes}

\Cref{tab:modes} summarizes the verifier alignment options and \cref{tab:app_triangle} reports mean TV against the unpadded full-sequence trainer forward $\Ptrain$. Calling unmodified public \texttt{VeXact} non-paged batch-invariant attention \citep{zhong2026vexact} on both $\Ptrain$ and $B = 8$ verification (1.5B) yields $224/224$ bitwise-equal logits ($\TV = 0$) and $448/448$ byte-identical KV rollback checks at $1.14\times$ $\Ptrain$ and $1.24\times$ verification cost. Executing the training forward in the verifier's exact chunked KV geometry (stock BF16, zero custom kernels) also gives $224/224$ $\TV = 0$ on 1.5B and 7B, but singleton backward is $21.5\times$ slower. Enabling \texttt{VLLM\_BATCH\_INVARIANT=1} only on the inference side without changing the \texttt{HF SDPA} trainer raises 7B TV from $0.330\%$ to $1.098\%$.

\begin{table}[htbp]
  \centering
  \caption{Verifier alignment options relative to each option's own trainer forward. $^\dagger$Static A800 224-row panels give $0.43\%$--$0.51\%$ ($1.02\%$ Llama-3.1-8B); live H800 7B \texttt{HF SDPA} anchors give $0.62\%$--$0.64\%$.}
  \label{tab:modes}
  \small
  \resizebox{\textwidth}{!}{%
  \begin{tabular}{llll}
    \toprule
    Verifier option & Implementation & TV vs.\ own trainer fwd & Cost profile \\
    \midrule
    Standard SDPA verifier & Stock PyTorch \texttt{HF SDPA} & $0.4\%$--$0.7\%^\dagger$ & No custom kernels; live 7B training anchor \\
    Paged FA3 verifier & \texttt{vLLM 0.21.0} V1 \texttt{FA3} & $0.4\%$--$0.8\%$ & Paged KV + CUDA graphs; up to $7{,}429$ tok/s \\
    Batch-invariant verifier & Public \texttt{VeXact} attention \citep{zhong2026vexact} & $0.00\%$ ($224/224$) & $1.14\times$ $\Ptrain$ fwd; $1.24\times$ verify ($B=8$) \\
    Chunk-matched trainer & Stock HF, chunked training fwd & $0.00\%$ ($224/224$) & No custom kernels; $21.5\times$ singleton bwd \\
    \bottomrule
  \end{tabular}}
\end{table}

\begin{table}[htbp]
  \centering
  \caption{Mean TV against full-sequence $\Ptrain$ (224 rows on 1.5B/7B; 48 rows on Llama-3.1-8B). Grouped \texttt{SDPA} verification eliminates $82.5\%$--$95.1\%$ of quantized drift.}
  \label{tab:app_triangle}
  \small
  \resizebox{\textwidth}{!}{%
  \begin{tabular}{lccccccc}
    \toprule
    Model (trainer) & Serial & $B=4$ & $B=8$ & $B=16$ & vLLM BF16 & vLLM INT8 & vLLM INT4 \\
    \midrule
    1.5B (\texttt{HF SDPA}) & 0.554\% & 0.465\% & 0.512\% & 0.511\% & 0.564\% & 2.924\% & 10.468\% \\
    7B (\texttt{HF SDPA}) & 0.430\% & 0.424\% & 0.428\% & 0.403\% & 0.330\% & 2.500\% & 6.171\% \\
    Llama-3.1-8B (\texttt{SDPA}) & 1.138\% & 1.031\% & 1.031\% & 1.020\% & 1.608\% & \textendash & \textendash \\
    \midrule
    1.5B (\texttt{HF eager}) & 0.662\% & 0.654\% & 0.735\% & 0.633\% & 2.645\% & 4.350\% & \textendash \\
    7B (\texttt{HF eager}) & 1.815\% & 1.830\% & 1.682\% & 1.644\% & 7.981\% & 8.529\% & \textendash \\
    \bottomrule
  \end{tabular}}
\end{table}

\FloatBarrier
\section{Training Details and Full 7B / 1.5B Tables}
\label{app:training}

\subsection{Generic GRPO Objective and Optimizer}

Let $R_i \in \{0, 1\}$ denote exact numeric correctness of response $y_i$ to prompt $x_i$ within a group of size $G$, let $\bar{R}$ and $s_R$ be the group mean and sample standard deviation, and let $T = \sum_i |y_i|$ be the total response tokens in an update opportunity. Each active opportunity performs one full-parameter AdamW update (FP32 master weights, learning rate $10^{-6}$, global gradient norm clip $1.0$, no KL term; skipped when all within-group advantages vanish) on
\[
  \mathcal{L} = -\frac{1}{T}\sum_i \frac{R_i - \bar{R}}{s_R + 10^{-6}} \sum_{t=1}^{|y_i|} \omega_{it} \log \pi_\theta(y_{it} \mid x_i, y_{i,<t}).
\]
Gradients are computed from smooth BF16 masked log-softmax scores evaluated in FP32; integer discretization controls sampling only. TIS-2 uses detached \emph{per-token} clipped marginal ratios $\omega_{it} = \min(2, p_{it} / q_{it})$ with deferred target scoring that skips rows in zero-advantage groups while keeping $T$ unchanged. SAKI-RL and Direct use unit weights $\omega_{it} = 1$. Held-out evaluation decodes greedily via BF16 vLLM (cap $512$) on all $1{,}319$ GSM8K test items and $500$ MATH-500 items (\texttt{Math-Verify 0.9.0}), averaging both equally for macro accuracy. Per-study prompt sets, caps, proposers, and target discretizations are specified below.

\subsection{Unified Three-Seed 7B H800 Training (17 Arms)}

All 17 runs in the unified H800 PCIe study (\cref{sec:learning}) use an isolated CUDA 13.0 stack (\texttt{torch 2.11.0+cu130}, \texttt{vllm 0.21.0}, \texttt{transformers 5.8.1}, \texttt{triton 3.6.0}, \texttt{math-verify 0.9.0}), $G = 6$ responses on $4$ prompts per opportunity, $16$ opportunities, $T = 1.0$ without truncation, training cap $384$, frozen BF16 proposers (1.5B with $B{=}5$ or 0.5B with $B{=}4$, chosen at $C{=}24$ on a separate tuning seed), and the two-level integer \texttt{CDF40} target law (\cref{app:proofs}).

\paragraph{Prompt selection.}
To probe generation-proposal separation under aggressive rollouts, we began with $96$ short text-only MATH training problems from Levels 3--5 (filtered against GSM8K and MATH-500) and narrowed them to $64$ prompts ($16$ Level 3, $24$ Level 4, $24$ Level 5) exhibiting a clear 7B-versus-1.5B pass-rate gap. All five main conditions and all three seeds ($2026121604$--$06$) traverse these exact $64$ prompts in identical order (with reversed TIS-2/SAKI-RL execution order on Seed~1). For reference, the frozen step-0 Qwen2.5-7B-Instruct checkpoint scores $88.02\%$ GSM8K, $57.20\%$ MATH-500, and $72.61\%$ macro accuracy.

\paragraph{Trainer architecture and replay audits.}
The integrated trainer shares BF16 actor weights zero-copy between the \texttt{vLLM V1 FA3} verifier and unpadded \texttt{HF SDPA} backward (checking CUDA graph addresses, eager/replay logits, and KV invalidation on every update), with GPU FP32 master weights and pinned-host \texttt{gpu-exact32} AdamW ($1.608$ s/step in 32 MiB chunks, vs.\ $2.852$ s staged and $1.706$ s in 64 MiB chunks). Two-step hard gates passed before training ($11.46$ s/step, $71.10$ GiB peak for SAKI-RL 1.5B). Sampled audits (steps 1, 8, 16) replayed $9{,}212$ rejections and $25{,}884$ bonus events with zero failures ($4.53 \times 10^{-8}$ mean TV vs.\ FP64 \texttt{CDF53} over $213{,}404$ rows). Total time across all 17 runs (including startup, snapshots, and evaluation) was $1.16$ GPU-hours.

\begin{table}[htbp]
  \centering
  \caption{Paired held-out accuracy differences (pp, $50{,}000$-draw paired bootstrap over evaluation items preserving pairings across seeds 2026121604--06) in the unified 7B H800 study.}
  \label{tab:app_h800_ci}
  \small
  \begin{tabular*}{\textwidth}{@{\extracolsep{\fill}}lcccc@{}}
    \toprule
    Comparison & GSM8K $\Delta$ [95\% CI] & MATH-500 $\Delta$ [95\% CI] & Macro $\Delta$ [95\% CI] & Seed range \\
    \midrule
    \texttt{saki-small} $-$ \texttt{tis2-small} & $+1.49$ $[+0.66, +2.35]$ & $-3.13$ $[-5.47, -0.80]$ & $-0.82$ $[-2.06, +0.40]$ & $-2.37$ to $+0.03$ \\
    \texttt{saki-tiny} $-$ \texttt{tis2-tiny} & $-1.06$ $[-1.95, -0.18]$ & $+0.27$ $[-1.53, +2.07]$ & $-0.40$ $[-1.39, +0.61]$ & $-2.80$ to $+1.15$ \\
    \texttt{saki-small} $-$ \texttt{direct} & $+1.69$ $[+0.73, +2.68]$ & $-3.07$ $[-5.27, -0.87]$ & $-0.69$ $[-1.88, +0.51]$ & $-1.53$ to $+0.16$ \\
    \texttt{saki-tiny} $-$ \texttt{direct} & $+0.71$ $[+0.03, +1.42]$ & $-2.67$ $[-4.47, -0.93]$ & $-0.98$ $[-1.93, -0.04]$ & $-2.02$ to $+0.24$ \\
    \texttt{saki-tiny} $-$ \texttt{saki-small} & $-0.99$ $[-1.84, -0.13]$ & $+0.40$ $[-1.40, +2.20]$ & $-0.29$ $[-1.28, +0.69]$ & $-1.33$ to $+0.37$ \\
    \bottomrule
  \end{tabular*}
\end{table}

\begin{table}[htbp]
  \centering
  \caption{Unified 7B H800 timing breakdown: per-opportunity mean (s, across 48 opportunities) and 16-opportunity wall clock by accounting boundary (s, mean of 3 seeds).}
  \label{tab:app_h800_wall}
  \small
  \resizebox{\textwidth}{!}{%
  \begin{tabular}{lcccccccccc}
    \toprule
    Arm & Step & Rollout & Grade & Backward & AdamW & Publish & Peak (GiB) & Prod.\ (16) & $+$ Replays & $+$ Eval \\
    \midrule
    \texttt{tis2-small} & 4.274 & 1.286 & 0.322 & 1.115 & 1.506 & 0.000 & 69.41 & 68.38 & 68.38 & 225.61 \\
    \texttt{saki-small} & 5.192 & 2.484 & 0.273 & 0.877 & 1.499 & 0.046 & 71.15 & 83.08 & 100.06 & 270.17 \\
    \texttt{tis2-tiny} & 3.021 & 0.682 & 0.601 & 0.672 & 1.023 & 0.000 & 67.58 & 48.33 & 48.33 & 213.65 \\
    \texttt{saki-tiny} & 4.218 & 1.900 & 0.263 & 0.746 & 1.257 & 0.039 & 68.91 & 67.48 & 83.14 & 245.77 \\
    \texttt{direct} & 6.126 & 3.658 & 0.236 & 0.843 & 1.318 & 0.039 & 67.26 & 98.01 & 98.01 & 253.24 \\
    \bottomrule
  \end{tabular}}
\end{table}

\begin{table}[htbp]
  \centering
  \caption{Per-seed records for all 17 runs in the unified 7B H800 study (15 main runs plus 2 Seed-0 \texttt{HF SDPA} verifier anchors). Across all six seed-proposer pairs, all three group counts lie strictly closer to Direct under SAKI-RL than under TIS-2. Matched 1.5B $\to$ 7B transitions (TIS-2 rows vs.\ SAKI-RL cols, $192$ groups): all-wrong $(60, 27, 3)$, mixed $(3, 45, 43)$, all-correct $(0, 0, 11)$.}
  \label{tab:app_h800_17}
  \small
  \resizebox{\textwidth}{!}{%
  \begin{tabular}{lcccccccccc}
    \toprule
    Run & Wrong/Mix/Right & Pos / 384 & Updates & Tokens & Prod.\ (s) & Peak (GiB) & GSM8K & MATH-500 & Macro & Verif.\ TV \\
    \midrule
    \texttt{tis2-small-s0} & 28/30/6 & 114 & 14 & 134,841 & 67.0 & 69.09 & 85.67\% & 63.00\% & 74.34\% & \textendash \\
    \texttt{saki-small-s0} & 17/22/25 & 216 & 13 & 119,580 & 78.9 & 71.11 & 85.82\% & 62.60\% & 74.21\% & 0.371\% \\
    \texttt{tis2-tiny-s0} & 45/19/0 & 40 & 10 & 140,980 & 46.3 & 66.97 & 88.86\% & 56.00\% & 72.43\% & \textendash \\
    \texttt{saki-tiny-s0} & 18/22/24 & 221 & 14 & 113,797 & 68.6 & 68.91 & 84.76\% & 61.00\% & 72.88\% & 0.747\% \\
    \texttt{direct-s0} & 15/22/27 & 225 & 13 & 115,143 & 96.4 & 66.88 & 86.20\% & 63.60\% & 74.90\% & \textendash \\
    \midrule
    \texttt{saki-small-s1} & 20/26/18 & 186 & 16 & 129,838 & 86.8 & 71.15 & 87.41\% & 60.00\% & 73.71\% & 0.449\% \\
    \texttt{tis2-small-s1} & 32/29/3 & 95 & 15 & 134,909 & 67.4 & 69.11 & 84.76\% & 62.60\% & 73.68\% & \textendash \\
    \texttt{saki-tiny-s1} & 19/19/26 & 217 & 13 & 118,188 & 67.4 & 68.48 & 85.75\% & 62.40\% & 74.07\% & 0.502\% \\
    \texttt{tis2-tiny-s1} & 48/15/1 & 35 & 9 & 140,801 & 49.9 & 67.58 & 87.64\% & 58.20\% & 72.92\% & \textendash \\
    \texttt{direct-s1} & 17/23/24 & 226 & 13 & 118,852 & 97.2 & 67.26 & 85.67\% & 64.80\% & 75.24\% & \textendash \\
    \midrule
    \texttt{tis2-small-s2} & 30/32/2 & 95 & 16 & 134,398 & 70.8 & 69.41 & 86.66\% & 64.40\% & 75.53\% & \textendash \\
    \texttt{saki-small-s2} & 26/24/14 & 170 & 16 & 132,744 & 83.6 & 71.07 & 88.32\% & 58.00\% & 73.16\% & 0.493\% \\
    \texttt{tis2-tiny-s2} & 44/20/0 & 42 & 12 & 140,447 & 48.8 & 66.96 & 85.29\% & 66.80\% & 76.05\% & \textendash \\
    \texttt{saki-tiny-s2} & 23/22/19 & 183 & 12 & 128,100 & 66.5 & 68.72 & 88.10\% & 58.40\% & 73.25\% & 0.390\% \\
    \texttt{direct-s2} & 19/24/21 & 198 & 14 & 121,577 & 100.4 & 66.64 & 84.61\% & 61.40\% & 73.00\% & \textendash \\
    \midrule
    \texttt{saki-hf-small-s0} & 18/23/23 & 218 & 15 & 119,549 & 104.3 & 73.57 & 86.81\% & 64.20\% & 75.50\% & 0.616\% \\
    \texttt{saki-hf-tiny-s0} & 16/23/25 & 234 & 12 & 115,429 & 95.6 & 71.03 & 85.37\% & 63.60\% & 74.48\% & 0.643\% \\
    \bottomrule
  \end{tabular}}
\end{table}

\begin{table}[htbp]
  \centering
  \caption{Independent frozen-policy repeated sampling before RL on the 64 MATH L3--5 prompts ($24$ repeats $\times 6$ responses $= 9{,}216$ answers / $1{,}536$ groups per policy; $36{,}864$ total). $\TV(\widehat{D}_Q^{\mathrm{mixed}})$ compares the empirical active prompt distribution against 7B BF16; 7B BF16 split-half ($12$ vs.\ $12$) noise floor is $10.28\%$ ($95\%$ $[7.85\%, 12.97\%]$).}
  \label{tab:app_repilot}
  \small
  \resizebox{\textwidth}{!}{%
  \begin{tabular}{lccccccc}
    \toprule
    vLLM proposer & Pass rate & $\Delta$ pass [95\% CI] & Wrong / Mix / Right & Mixed rate & $\TV(\widehat{D}_Q^{\mathrm{mixed}})$ & $12$-vs-$12$ TV & Corr.\ $r(a_Q, a_P)$ \\
    \midrule
    7B BF16 (ref) & 51.05\% & \textendash & 483 / 601 / 452 & 39.13\% & ref & 10.28\% & 1.000 \\
    7B FP8 & 51.32\% & $+0.27$ $[-0.82, +1.31]$ & 486 / 577 / 473 & 37.57\% & 8.11\% & 10.58\% & 0.973 \\
    7B INT4 & 49.53\% & $-1.52$ $[-3.77, +0.74]$ & 495 / 608 / 433 & 39.58\% & 14.03\% & 15.85\% & 0.891 \\
    \textbf{1.5B BF16} & \textbf{25.89\%} & $\mathbf{-25.16}$ $[-31.08, -19.36]$ & \textbf{732 / 744 / 60} & \textbf{48.44\%} & \textbf{43.37\%} & \textbf{43.83\%} & \textbf{0.217} \\
    \bottomrule
  \end{tabular}}
\end{table}

\FloatBarrier
\subsection{Independent Preregistered 1.5B Direct-Sampling Control}

\Cref{tab:app_15b_32} reports a separate preregistered dual-seed 32-step Qwen2.5-1.5B paired run on A800 (disjoint 128-prompt GSM8K splits per seed, cap $256$, $T = 1.0$, \texttt{HF eager} BF16 target with FP64 \texttt{CDF53}, opposite execution order per physical GPU, pre-specified noninferiority margin $-2.00$ pp at $\alpha = 0.05$). Grouped INT8 verification cuts per-token time by $12.8\%$--$13.1\%$ across both orders and passes pooled noninferiority ($-0.87 > -2.00$ pp).

\begin{table}[htbp]
  \centering
  \caption{Preregistered dual-seed 32-step Qwen2.5-1.5B comparison (\texttt{HF eager} target, opposite execution order per seed).}
  \label{tab:app_15b_32}
  \small
  \resizebox{\textwidth}{!}{%
  \begin{tabular}{lcccccc}
    \toprule
    Seed (order) & Direct (ms/tok) & Grouped INT8 & Speedup & Step-32 Macro (Dir / Grp) & $\Delta$ / 95\% LB & Mixed (Dir / Grp) \\
    \midrule
    Seed A (Dir $\to$ Grp) & 79.62 (3.05 h) & 69.46 (2.62 h) & $-12.76\%$ & 56.38\% / 57.42\% & $+1.04$ / $-0.28$ pp & 71/128 vs.\ 80/128 \\
    Seed B (Grp $\to$ Dir) & 79.59 (2.91 h) & 69.16 (2.47 h) & $-13.11\%$ & 56.80\% / 55.91\% & $-0.89$ / $-2.21$ pp & 74/128 vs.\ 78/128 \\
    \midrule
    \textbf{Pooled (equal wt.)} & \textbf{79.61} & \textbf{69.31} & $\mathbf{-12.9\%}$ & \textbf{56.59\% / 56.67\%} & $\mathbf{+0.08 / -0.87}$ \textbf{pp} & \textbf{145/256 vs.\ 158/256} \\
    \bottomrule
  \end{tabular}}
\end{table}

\FloatBarrier
\section{H800 Cost Law and Full H800 / A800 Serving Tables}
\label{app:systems}

\subsection{Twelve-Point H800 7B Cost-Law Calibration}

\begin{figure}[htbp]
  \centering
  \includegraphics{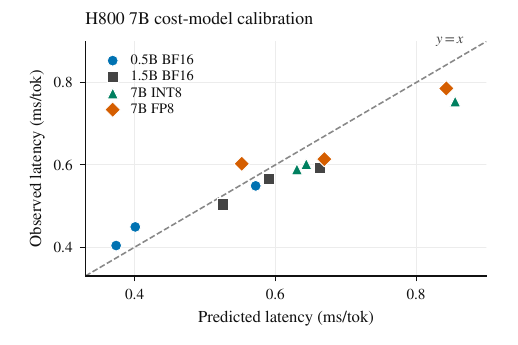}
  \caption{\textbf{H800 7B cost-model calibration.} Predicted vs.\ observed latency across $12$ held-out no-bonus configurations ($4$ proposers $\times$ $B \in \{2, 4, 8\}$; $r = 0.974$, $\mathrm{MARE} = 7.91\%$, $4/4$ optimal width match; \cref{tab:app_h800_law}).}
  \label{fig:app_systems}
\end{figure}

\Cref{tab:app_h800_law} and \cref{fig:app_systems} report the $12$ held-out H800 7B no-bonus predictions from \eqref{eq:cost} ($r = 0.974$, $\mathrm{MARE} = 7.91\%$, $4/4$ exact optimal width match, $0\%$ latency regret). Pilot calibration and held-out evaluation use disjoint GSM8K prompts.

\begin{table}[htbp]
  \centering
  \caption{Held-out predicted / observed latency (ms/committed token) on H800 7B (\texttt{vLLM 0.21.0} V1, no-bonus regime, $r = 0.974$, $\mathrm{MARE} = 7.91\%$). Bold marks the fastest measured width per proposer; \eqref{eq:cost} selects the exact optimum for $4/4$ proposers.}
  \label{tab:app_h800_law}
  \small
  \begin{tabular*}{\textwidth}{@{\extracolsep{\fill}}lccc@{}}
    \toprule
    Proposer & $B = 2$ & $B = 4$ & $B = 8$ \\
    \midrule
    0.5B BF16 & 0.5720 / 0.5490 & 0.4009 / 0.4493 & \textbf{0.3737} / \textbf{0.4040} \\
    1.5B BF16 & 0.6630 / 0.5932 & \textbf{0.5251} / \textbf{0.5038} & 0.5908 / 0.5661 \\
    7B INT8 & 0.8555 / 0.7541 & 0.6440 / 0.6020 & \textbf{0.6306} / \textbf{0.5894} \\
    7B FP8 & 0.8429 / 0.7858 & 0.6696 / 0.6140 & \textbf{0.5522} / \textbf{0.6025} \\
    \bottomrule
  \end{tabular*}
\end{table}

\subsection{Full H800 PCIe (\texttt{vLLM 0.21.0} V1) and A800 SXM4 (\texttt{vLLM 0.6.6.post1}) Serving Tables}

On H800 PCIe, measured hardware rates are $1{,}776$ GB/s copy and $506$ TFLOP/s BF16 GEMM (yielding a projection-only decode floor of $0.0600$ ms/tok at $C{=}128, B{=}3$ vs.\ $0.1084$ ms/tok measured decode; full breakdown: prefill $0.0262$, proposal $0.0293$, verify $0.0705$, decision $0.0071$ ms/tok). A unary $\exp$ microbenchmark on $160 \times 152{,}064$ elements (including reads and writes) measures $0.9207$ ms in FP64 versus $0.1114$ ms in FP32 ($8.27\times$ faster; FP32 copy takes $0.1110$ ms). Adding an FP32 probability guard with a conservative relative error band preserves FP64 \texttt{CDF53} and cuts $C{=}32, B{=}4$ latency from $0.3130$ to $0.3044$ ms/tok (largest guard error $4.11 \times 10^9$ counts out of $2^{53}$, $1.52\%$ of the band, $0$ natural fallbacks, $384$ forced boundary checks). Switching to deterministic FP32-exp two-level integer \texttt{CDF40} further cuts latency to $0.2733$ ms/tok ($-12.7\%$ total; decision $0.05244 \to 0.01278$ ms/tok, $4.10\times$), producing identical tokens across all $16{,}537$ committed tokens in three paired repeats ($4.61 \times 10^{-8}$ mean TV vs.\ FP64 \texttt{CDF53} over $2{,}158{,}838$ physical verifier rows).

\Cref{tab:app_h800_all} lists all 22 matched H800 PCIe configurations (widths $\{16{:}5, 32{:}5, 48{:}5, 64{:}4, 96{:}4, 128{:}3\}$ chosen from a 36-cell pilot on a separate tuning seed; $B{=}4$ retained at $N{=}48, C{=}32$; 14B/0.5B uses $60.2$ GiB peak; RLE wire takes $143.86$ B/proposal at $0.01419$ ms/proposal over a host-local Unix socket; all $174$ timed H800 runs replayed $212{,}145$ rejections and $225{,}189$ bonuses with zero failures). \Cref{tab:app_h800_abl} summarizes key one-factor H800 ablations (promotion required $\ge 1.5\%$ time reduction and exact agreement with the declared numerical law). \Cref{tab:app_a800_r3} reports the A800 SXM4 matrix ($92/92$ replayed, $105{,}406$ rejections, $107{,}031$ bonuses, FP64 \texttt{CDF53}, $\max$ mass error $67$ counts vs.\ $2 \times 10^6$ guard, RLE wire $145.8$ B/proposal at $0.01217$ ms/proposal).

\begin{table}[htbp]
  \centering
  \caption{All 22 matched H800 PCIe serving configurations (ms/committed token, median of stated runs on new seeds). Native tiny/small columns report tuned native vLLM V1 baseline time per token (generation alone, width in parentheses).}
  \label{tab:app_h800_all}
  \small
  \resizebox{\textwidth}{!}{%
  \begin{tabular}{lccccccccccccc}
    \toprule
    Target/prop. & $N$/cap & $C$/$B$ & Runs & SAKI & tok/s & BF16 & $+$score & vs.\ gen & vs.\ scored & Native tiny & Native small & $Q$ TV & Verif.\ TV \\
    \midrule
    7B/0.5B & 48/128 & 16/5 & 3 & 0.4066 & 2,459 & 0.6834 & 0.7852 & $-40.5\%$ & $-48.2\%$ & \textendash & \textendash & 25.46\% & 0.75\% \\
    7B/0.5B & 48/128 & 32/4 & 3 & 0.2767 & 3,614 & 0.4681 & 0.5699 & $-40.9\%$ & $-51.4\%$ & 0.3975 (3) & 0.3899 (2) & 24.34\% & 0.74\% \\
    7B/0.5B & 48/128 & 32/5 & 3 & 0.2731 & 3,661 & 0.4681 & 0.5699 & $-41.7\%$ & $-52.1\%$ & 0.3975 (3) & 0.3899 (2) & 23.48\% & 0.50\% \\
    7B/0.5B & 48/256 & 16/5 & 3 & 0.4179 & 2,393 & 0.7772 & 0.8891 & $-46.2\%$ & $-53.0\%$ & \textendash & \textendash & 27.08\% & 0.76\% \\
    7B/0.5B & 48/256 & 32/4 & 3 & 0.2906 & 3,441 & 0.5380 & 0.6440 & $-46.0\%$ & $-54.9\%$ & 0.3890 (2) & 0.4111 (2) & 22.63\% & 0.76\% \\
    7B/0.5B & 48/256 & 32/5 & 3 & 0.2853 & 3,506 & 0.5380 & 0.6440 & $-47.0\%$ & $-55.7\%$ & 0.3890 (2) & 0.4111 (2) & 21.83\% & 0.43\% \\
    7B/0.5B & 128/256 & 16/5 & 3 & 0.3750 & 2,667 & 0.6498 & 0.7562 & $-42.3\%$ & $-50.4\%$ & \textendash & \textendash & 21.12\% & 0.54\% \\
    7B/0.5B & 128/256 & 32/5 & 3 & 0.2275 & 4,396 & 0.3895 & 0.5036 & $-41.6\%$ & $-54.8\%$ & \textendash & \textendash & 19.36\% & 0.43\% \\
    7B/0.5B & 128/256 & 48/5 & 3 & 0.1872 & 5,341 & 0.2964 & 0.4089 & $-36.8\%$ & $-54.2\%$ & \textendash & \textendash & 21.16\% & 0.59\% \\
    7B/0.5B & 128/256 & 64/4 & 3 & 0.1725 & 5,797 & 0.2564 & 0.3785 & $-32.7\%$ & $-54.4\%$ & 0.1947 (2) & 0.2242 (2) & 20.56\% & 0.55\% \\
    7B/0.5B & 128/256 & 96/4 & 3 & 0.1475 & 6,781 & 0.2225 & 0.3482 & $-33.7\%$ & $-57.7\%$ & \textendash & \textendash & 20.54\% & 0.53\% \\
    7B/0.5B & 128/256 & 128/3 & 3 & 0.1346 & 7,429 & 0.1727 & 0.2971 & $-22.1\%$ & $-54.7\%$ & 0.1509 (2) & 0.1735 (2) & 21.73\% & 0.57\% \\
    7B/0.5B & 128/512 & 16/5 & 1 & 0.3951 & 2,531 & 0.7016 & 0.8168 & $-43.7\%$ & $-51.6\%$ & \textendash & \textendash & 19.77\% & 0.53\% \\
    7B/0.5B & 128/512 & 32/5 & 1 & 0.2355 & 4,246 & 0.4181 & 0.5433 & $-43.7\%$ & $-56.7\%$ & \textendash & \textendash & 19.17\% & 0.57\% \\
    7B/0.5B & 128/512 & 48/5 & 1 & 0.1979 & 5,052 & 0.3443 & 0.4802 & $-42.5\%$ & $-58.8\%$ & \textendash & \textendash & 23.87\% & 0.81\% \\
    7B/0.5B & 128/512 & 64/4 & 1 & 0.1884 & 5,309 & 0.2768 & 0.4393 & $-32.0\%$ & $-57.1\%$ & \textendash & \textendash & 19.35\% & 0.50\% \\
    7B/0.5B & 128/512 & 96/4 & 1 & 0.1800 & 5,557 & 0.2671 & 0.4275 & $-32.6\%$ & $-57.9\%$ & \textendash & \textendash & 18.93\% & 0.41\% \\
    7B/0.5B & 128/512 & 128/3 & 1 & 0.1696 & 5,897 & 0.2116 & 0.3510 & $-19.9\%$ & $-51.7\%$ & \textendash & \textendash & 20.17\% & 0.68\% \\
    7B/FP8 & 48/128 & 32/4 & 3 & 0.4380 & 2,283 & 0.4681 & 0.5699 & $-6.4\%$ & $-23.1\%$ & 0.3975 (3) & 0.3899 (2) & 2.79\% & 0.64\% \\
    7B/INT8 & 48/128 & 32/4 & 3 & 0.4374 & 2,286 & 0.4681 & 0.5699 & $-6.6\%$ & $-23.2\%$ & 0.3975 (3) & 0.3899 (2) & 4.96\% & 0.50\% \\
    7B/1.5B & 48/128 & 32/4 & 3 & 0.3464 & 2,887 & 0.4681 & 0.5699 & $-26.0\%$ & $-39.2\%$ & 0.3975 (3) & 0.3899 (2) & 18.26\% & 0.71\% \\
    14B/0.5B & 48/128 & 32/4 & 3 & 0.4355 & 2,296 & 0.8520 & 1.0532 & $-48.9\%$ & $-58.6\%$ & \textendash & \textendash & 19.26\% & 0.78\% \\
    \bottomrule
  \end{tabular}}
\end{table}

\begin{table}[htbp]
  \centering
  \caption{Key H800 PCIe one-factor ablations ($0.5\mathrm{B}\to 7\mathrm{B}$, $C{=}32, B{=}4$, cap $128$, tuning seed, 3 runs; split control at cap $512$, 1 run).}
  \label{tab:app_h800_abl}
  \small
  \resizebox{\textwidth}{!}{%
  \begin{tabular}{llcccc}
    \toprule
    Variant & Description & ms/tok & Decision ms/tok & Verif.\ TV & Retained \\
    \midrule
    Baseline & \texttt{FA3} verifier, FP64 \texttt{CDF53} & 0.3130 & 0.05244 & 0.66\% & control \\
    \texttt{HF SDPA} control & Stock \texttt{HF SDPA} verifier & 0.5255 & 0.05419 & 0.67\% & no \\
    FlashInfer verifier & FlashInfer attention backend & 0.3222 & 0.05340 & 2.14\% & no \\
    \texttt{FA\_SPLITS} $1$ vs.\ $0$ & Split-KV control (cap $512$) & 0.3763 / 0.3780 & 0.0633 / 0.0629 & 0.74 / 0.73\% & $1$ kept \\
    FP64 compact / tree & Compact CDF / Triton tree control & 0.3098 / 0.2863 & 0.0494 / 0.0257 & 0.66\% & no / control \\
    FP32 guard & FP32 guard (preserves \texttt{CDF53}) & 0.3044 & 0.04257 & 0.66\% & \textbf{yes} ($+2.7\%$) \\
    FP32-exp \texttt{CDF40} & Two-level integer law (TV $4.61\times 10^{-8}$) & \textbf{0.2733} & \textbf{0.01278} & 0.66\% & \textbf{yes} ($+10.2\%$) \\
    Tiled / int-only & Packet-hit residual / cached int expand & 0.2743 / 0.2772 & 0.0138 / 0.0166 & 0.66\% & no \\
    \bottomrule
  \end{tabular}}
\end{table}

\begin{table}[t!]
  \centering
  \caption{A800 SXM4 end-to-end time per committed token ($0.5\mathrm{B}\to 7\mathrm{B}$, \texttt{vLLM 0.6.6.post1}, FP64 \texttt{CDF53}, ms/committed token). Earlier iterations reached $0.8680$ and $0.5021$ ms/tok at $48/128$ $C{=}32, B{=}4$. Tuned native baseline (gen alone) is $0.6498$ at $48/128$ and $0.6734$ at $48/256$.}
  \label{tab:app_a800_r3}
  \small
  \resizebox{\textwidth}{!}{%
  \begin{tabular}{ccccccccccc}
    \toprule
    $N$/cap & $C$/$B$ & Runs & SAKI & Pre & Decode & tok/s & BF16 & $+$score & vs.\ gen / vs.\ scored & Verif.\ TV \\
    \midrule
    48/128 & 8/6 & 3 & 0.8812 & 0.0688 & 0.8124 & 1,135 & 1.6772 & 1.8481 & $-47.5\%$ / $-52.3\%$ & 0.56\% \\
    48/128 & 16/5 & 3 & 0.5238 & 0.0605 & 0.4626 & 1,909 & 0.9413 & 1.1144 & $-44.4\%$ / $-53.0\%$ & 0.79\% \\
    48/128 & 32/4 & 3 & \textbf{0.3976} & 0.0586 & 0.3401 & 2,515 & 0.6604 & 0.8338 & $-39.8\%$ / $-52.3\%$ & 0.71\% \\
    48/256 & 32/4 & 3 & 0.4155 & 0.0463 & 0.3692 & 2,407 & 0.6800 & 0.8661 & $-38.9\%$ / $-52.0\%$ & 0.56\% \\
    128/256 & 16/5 & 3 & 0.4743 & 0.0494 & 0.4270 & 2,108 & 0.9216 & 1.1012 & $-48.5\%$ / $-56.9\%$ & 0.60\% \\
    128/256 & 32/4 & 3 & 0.3375 & 0.0467 & 0.2908 & 2,963 & 0.5897 & 0.7816 & $-42.8\%$ / $-56.8\%$ & 0.61\% \\
    128/256 & 48/4 & 3 & 0.2754 & 0.0479 & 0.2275 & 3,631 & 0.4848 & 0.6680 & $-43.2\%$ / $-58.8\%$ & 0.58\% \\
    128/256 & 64/4 & 3 & 0.2700 & 0.0479 & 0.2239 & 3,704 & 0.4114 & 0.6017 & $-34.4\%$ / $-55.1\%$ & 0.60\% \\
    128/256 & 64/3 & 3 & \textbf{0.2578} & 0.0521 & 0.2057 & \textbf{3,879} & 0.4114 & 0.6017 & $-37.3\%$ / $-57.2\%$ & 0.51\% \\
    128/512 & 32/4 & 1 & 0.3227 & 0.0460 & 0.2767 & 3,099 & 0.6098 & 0.8243 & $-47.1\%$ / $-60.9\%$ & 0.54\% \\
    128/512 & 64/4 & 1 & 0.2815 & 0.0465 & 0.2350 & 3,552 & 0.4567 & 0.6729 & $-38.4\%$ / $-58.2\%$ & 0.41\% \\
    \bottomrule
  \end{tabular}}
\end{table}

\end{document}